\documentclass[10pt,twocolumn,letterpaper]{article}

\usepackage{amsmath,amsfonts,bm}

\def\eqref#1{equation~\ref{#1}}

\def\1{\bm{1}}

\def\vzero{{\bm{0}}}

\def\vmu{{\bm{\mu}}}

\def\vx{{\bm{x}}}

\def\vz{{\bm{z}}}

\def\mI{{\bm{I}}}

\def\mSigma{{\bm{\Sigma}}}

\DeclareMathAlphabet{\mathsfit}{\encodingdefault}{\sfdefault}{m}{sl}
\SetMathAlphabet{\mathsfit}{bold}{\encodingdefault}{\sfdefault}{bx}{n}

\def\gN{{\mathcal{N}}}

\usepackage[pagenumbers]{cvpr} 

\definecolor{cvprblue}{rgb}{0.21,0.49,0.74}
\usepackage[pagebackref,breaklinks,colorlinks,allcolors=cvprblue]{hyperref}
\usepackage{url}
\usepackage{multirow}
\usepackage{color}
\usepackage{booktabs}
\usepackage{tabularx}
\usepackage{makecell}
\usepackage{array}
\usepackage{amssymb}
\usepackage{bm}
\usepackage{graphicx}
\usepackage{capt-of}
\usepackage{wrapfig}
\usepackage{cuted}
\usepackage{caption}
\usepackage{float}
\usepackage{xcolor}
\usepackage{enumitem}
\usepackage{amsmath}

\newcommand{\yes}{\(\checkmark\)}
\newcommand{\no}{\(\times\)}

\newcommand{\bno}{\(\bm{\times}\)}

\renewcommand{\tabularxcolumn}[1]{m{#1}}
\renewcommand{\thesubfigure}{\arabic{subfigure}}
\def\confName{CVPR}
\def\confYear{2027}

\title{Finding a Reference in the Reference-Free: Revealing Image Quality through Diffusion Inversion Gaussianity}

\author{
    Kejin Li$^{1}$\thanks{Equal contribution.} \quad
    Fangyuan Qi$^{1,*}$ \quad
    Yue Shi$^{2}$ \quad
    Jiezhang Cao$^{1}$\thanks{Corresponding author.}\\[4pt]
    $^{1}$Shanghai Jiao Tong University \quad
    $^{2}$Shanghai Artificial Intelligence Laboratory
}

\newif\ifsupplementonly

\usepackage{placeins}               
\begin{document}
\ifsupplementonly
  \clearpage
\setcounter{page}{1}

\maketitlesupplementary
\section{Controls for the Source of the Quality Signal}
\label{sec:supp_quality_signal_controls}

\subsection{Quality Signal Beyond VAE Encoding}
\label{sec:supp_vae_control}

We apply the same DIGS$^{*}$ readout to the SDXL VAE encoder output
and to the terminal latent obtained after 20 DDIM inversion steps.
On KonIQ-10k, SROCC increases from $0.284$ to $0.696$ and PLCC
from $0.314$ to $0.698$ (Table~\ref{tab:supp_quality_signal_controls}).
The VAE-only pipeline has a lower reconstruction MSE
($0.001$ versus $0.004$), yet yields substantially weaker agreement
with MOS. Diffusion inversion therefore makes quality-related
variation more accessible to the same statistical readout.


\subsection{Inversion Error}
\label{sec:supp_inversion_fidelity}

We compare three inversion operators and three diffusion backbones,
using SDXL with 20-step DDIM inversion as the common reference.
We reverse the inversion trajectory and measure round-trip error
as the image-space mean squared error (MSE) between the
reconstruction and the input on the same pixel grid in Table \ref{tab:supp_quality_signal_controls}.


To highlight EDICT's near-lossless latent recovery compared with other inversion operators, 
we report a latent-space round-trip MSE of
$\approx 0$ for EDICT in \textit{Table~4(a) of the main paper}. This error
is measured between the original VAE latent and the latent
recovered after inversion and denoising, before decoding.
For comparison on a common basis, Table \ref{tab:supp_quality_signal_controls} of this
supplement reports image-space MSE for all operators. In that
comparison, EDICT yields an MSE of $0.001$, matching the
VAE-only reconstruction error to the reported precision.


\medskip

\noindent\textbf{Inversion operators.}
With SDXL fixed, EDICT~\cite{wallace2023edict} achieves an
SROCC/PLCC of $0.694/0.695$ and recovers the input latent almost exactly.  We compute DIGS$^{*}$ separately on the two coupled
terminal latents and average their scores before evaluating
correlations. EDICT's SROCC and PLCC are within $0.002$ and $0.003$
of DDIM~\cite{song2020ddim}, respectively. Euler~\cite{karras2022edm}
has a larger reconstruction error of $0.011$ and lower correlations
of $0.651/0.638$. Thus, the quality signal persists at negligible
round-trip error and weakens with the larger error observed for Euler.

\medskip

\noindent\textbf{Diffusion backbones.}
From SDXL~\cite{podell2024sdxl} to DiT~\cite{peebles2023dit} and
PixelDiT~\cite{yu2026pixeldit}, image-space reconstruction MSE increases from
$0.004$ to $0.020$ and $0.057$, while SROCC decreases from $0.696$
to $0.568$ and $0.450$. PLCC follows the same ordering, decreasing
from $0.698$ to $0.569$ and $0.427$. Together with the EDICT result,
this pattern argues against round-trip reconstruction error as the
primary source of the quality signal. Instead, it suggests that
larger inversion errors can obscure quality-related variation in
the terminal latent and make perceptual rankings harder to recover.

\begin{table}[H]
    \centering
    \caption{DIGS$^{*}$ correlations with MOS on KonIQ-10k.
    The VAE-only row reports reconstruction MSE after encoding
    and decoding. The inversion rows report round-trip image
    reconstruction MSE. SDXL with 20-step DDIM is the common
    reference for the operator and backbone comparisons.}
    \label{tab:supp_quality_signal_controls}
    \small
    \setlength{\tabcolsep}{4pt}
    \begin{tabular}{@{}lccc@{}}
        \toprule
        Configuration & SROCC & PLCC &  MSE \\
        \midrule
        VAE-only & 0.284 & 0.314 & 0.001 \\
        \midrule
        \multicolumn{4}{@{}l}{\textit{Inversion operators with SDXL}} \\
        DDIM (20 steps) & 0.696 & 0.698 & 0.004 \\
        EDICT           & 0.694 & 0.695 & 0.001 \\
        Euler           & 0.651 & 0.638 & 0.011 \\
        \midrule
        \multicolumn{4}{@{}l}{\textit{Diffusion backbones}} \\
        SDXL     & 0.696 & 0.698 & 0.004 \\
        DiT      & 0.568 & 0.569 & 0.020 \\
        PixelDiT & 0.450 & 0.427 & 0.057 \\
        \bottomrule
    \end{tabular}
\end{table}

\medskip

\noindent\textbf{Inversion steps}
\begin{table}[h]
    \centering
    \caption{Image-space round-trip MSE across DDIM step counts.
    All MSE statistics are reported in units of $10^{-3}$.}
    \label{tab:ddim_step_mse}
    \begin{tabular}{@{}rrrr@{}}
        \toprule
        Steps & Mean & Median & Std. \\
        \midrule
        10  & 4.937 & 3.129 & 5.600 \\
        15  & 4.342 & 2.385 & 5.233 \\
        20  & 4.207 & 2.255 & 5.428 \\
        25  & 4.037 & 2.129 & 5.440 \\
        50  & 3.277 & 1.351 & 5.144 \\
        75  & 2.758 & 1.010 & 4.701 \\
        100 & 2.672 & 0.930 & 4.653 \\
        \bottomrule
    \end{tabular}
\end{table}

\begin{table}[h]
    \centering
    \caption{Correlations with MOS across EDICT step counts.
    The maximum latent round-trip MSE across the tested step counts
    is on the order of $10^{-25}$.}
    \label{tab:edict_step_iqa}
    \begin{tabular}{@{}rrr@{}}
        \toprule
        Steps & SROCC & PLCC \\
        \midrule
        10  & 0.780 & 0.775 \\
        15  & 0.778 & 0.772 \\
        20  & 0.774 & 0.767 \\
        25  & 0.770 & 0.762 \\
        50  & 0.752 & 0.742 \\
        75  & 0.406 & 0.385 \\
        100 & 0.530 & 0.503 \\
        \bottomrule
    \end{tabular}
\end{table}

We conduct both the DDIM and EDICT step-count analyses on KonIQ-Dev, the same development subset used in \textit{Figure~7 of the main paper}. Both DDIM correlations with MOS rise from 10 to 20 steps and decline thereafter. The mean image-space round-trip MSE decreases across the measured DDIM settings (Table~\ref{tab:ddim_step_mse}), so improved reconstruction fidelity may contribute to the initial gains. With EDICT, both SROCC and PLCC show an overall downward trend as the step count increases, with latent round-trip MSE remaining negligible throughout (Table~\ref{tab:edict_step_iqa}). The peak at 20 DDIM steps is consistent with the combined influence of reconstruction fidelity and other step-dependent factors.

\subsection{Comparison with Local Variance Readouts}
\label{sec:supp_local_variance}

We test how much of the quality signal can be recovered from local
variance alone. For each image in the KonIQ-10k test split, we apply
four readouts to the same terminal latent obtained with SDXL and
20-step DDIM inversion. For the two variance-based readouts, we
partition the latent into non-overlapping $8 \times 8$ spatial
patches and compute the variance $v_{p,c}$ over the spatial
coefficients in each patch $p$ and channel $c$, before any
standardization. Given $P$ patches and $C$ channels, we define
the degradation scores as
\begin{align}
    S_{\mathrm{var}}
    &= -\frac{1}{PC}
       \sum_{p=1}^{P}\sum_{c=1}^{C} v_{p,c}, \\
    S_{\mathrm{unit}}
    &= \frac{1}{PC}
       \sum_{p=1}^{P}\sum_{c=1}^{C} \left|v_{p,c}-1\right|.
\end{align}
The first score measures the tendency toward lower local variance,
and the second measures the average deviation from the unit variance
of the Gaussian prior. We orient all scores so that larger values
indicate higher quality before computing SROCC and PLCC with MOS.

\begin{table}[t]
    \centering
    \caption{MOS correlations on KonIQ-10k. All
    readouts use the same terminal SDXL latents obtained with
    20-step DDIM inversion.}
    \label{tab:supp_local_variance}
    \begin{tabular}{lcc}
        \toprule
        Readout & SROCC $\uparrow$ & PLCC $\uparrow$ \\
        \midrule
        Mean local variance          & 0.120 & 0.081 \\
        Deviation from unit variance & 0.100 & 0.045 \\
        DIGS                         & 0.516 & 0.482 \\
        DIGS$^*$                     & \textbf{0.696} & \textbf{0.698} \\
        \bottomrule
    \end{tabular}
\end{table}

As shown in Table~\ref{tab:supp_local_variance}, DIGS improves
SROCC by $0.3966$ over the stronger variance-based readout.
DIGS$^*$ raises the correlation to $0.6964$ with additional
channel-wise and spatial statistics. These results indicate that
the higher-order and spatial statistics of the inversion latent
capture quality-related variation beyond these two summaries of
local variance.

\subsection{Diffusion-Based Training-Free Baselines }
We evaluate two alternative training-free readouts of the same frozen
SDXL on KonIQ-10K, using the same empty prompt and preprocessing as DIGS. Score
directions are fixed a priori under the compatibility hypothesis.
\textbf{Reconstruction error} uses $-\mathrm{MSE}_i$ from the 20-step DDIM
round trip (Sec.~\ref{sec:supp_inversion_fidelity}) because a smaller reconstruction error indicates better compatibility with the diffusion prior and the quality score should increase as MSE decreases.
\textbf{Likelihood} uses diffusion ELBO\cite{ho2020denoising} estimated in the latent space. We evaluate 10 timesteps uniformly spaced in [$50$, $950$] with four noise
samples per timestep, average the SNR-weighted noise-prediction errors over latent dimensions, and use the negative of this loss as the score. Higher scores indicate greater compatibility with the diffusion model and are expected to indicate higher quality.

\begin{table}[h]
\centering
\caption{Diffusion-based training-free readouts (SROCC/PLCC).}
\label{tab:supp_diffusion_baselines}
\begin{tabular}{lcc}
\toprule
Readout & KonIQ-10k SROCC & KonIQ-10k PLCC \\
\midrule
$-$Recon. MSE      & $-$0.416  & $-$0.278  \\
Likelihood         & $-$0.141   &  $-$0.131  \\
DIGS$^*$           & 0.696  &  0.698  \\
\bottomrule
\end{tabular}
\end{table}
Neither diffusion-based readout provides a reliable quality signal in the direction opposite to the compatibility hypothesis. In contrast, DIGS$^*$ is computed from the same frozen SDXL, the same empty prompt, and the same terminal latent, yet reaches $0.696/0.698$. Thus, the quality information exposed by diffusion inversion is not captured by how well or how likely the model explains an image, but by the distributional shape of the inverted latent relative to the Gaussian prior. Reconstruction error is larger for detailed, high-quality images,
which are harder to reconstruct. After
controlling for reconstruction error, DIGS$^*$ retains a partial Spearman
correlation of 0.614 with MOS on KonIQ-10k, preserving most of
its original correlation (0.696) and suggesting that its quality signal
does not arise from reconstruction error.

\subsection{Distortion Severity at Fixed Image Content}
\label{sec:supp_fixed_content}

To test whether DIGS tracks severity within individual images,
we use the 81 pristine source images in KADID-10k. For each
source image $i$ and distortion type $d$, we form a six-image
sequence from the pristine image (level~0) and its five distorted
versions (levels~1--5). This design holds the source content and
distortion type fixed within each sequence.

We measure pairwise severity ranking accuracy over all
$\binom{6}{2}=15$ pairs of severity levels. Let $S$ denote a
score oriented so that larger values indicate greater degradation.
For distortion type $d$, the accuracy is
\begin{equation}
    A_d(S)
    =
    \frac{1}{15N}
    \sum_{i=1}^{N}
    \sum_{0 \leq a < b \leq 5}
    \mathbf{1}\!\left[
        S(x_{i,d,b}) > S(x_{i,d,a})
    \right],
    \label{eq:supp_pairwise_severity_accuracy}
\end{equation}
where $N$ is the number of source images and $x_{i,d,a}$ is
the image at severity level $a$. A pair counts as correct when
the more severely distorted image receives a strictly higher
score. Ties count as incorrect. We also compute Spearman's
$\rho_{i,d}$ between the six DIGS and DIGS$^{*}$ scores and their severity
levels. Section~\ref{sec:supp_texture_analysis} reports the
distribution of these correlations by source texture.

For the method comparison, we use all 25 types of distortions in KADID-10k dataset.  Across the resulting $81 \times 25 \times 15 = 30{,}375$ within-source pairs,
DIGS$^{*}$ correctly orders $78.77\%$ of $30{,}375$ pairs.

\begin{table}[H]
    \centering
    \caption{Within-source pairwise severity ranking on KADID-10k.
      All methods are evaluated on the same 30,375 pairs across
      all 25 distortion types. }
    \label{tab:supp_fixed_content_baselines}
    \small
    \setlength{\tabcolsep}{6pt}
    \begin{tabular}{@{}lc@{}}
        \toprule
        Method & Pairwise accuracy (\%) \\
        \midrule
        DIGS$^{*}$     & $\mathbf{78.77}$ \\
        DIGS     & 76.39 \\
        CLIP-IQA & 78.12 \\
        NIQE     & 70.90 \\
        IL-NIQE  & 77.27 \\
        PIQE     & 66.48 \\
        \bottomrule
    \end{tabular}
\end{table}

Because each comparison holds the source content and distortion type
fixed, differences in source content cannot account for the observed
ordering. Across the KADID-10k dataset, DIGS$^{*}$ correctly
orders $78.77\%$ of the severity pairs. This shows that the inversion
statistics respond to changes in degradation within the same image,
providing a quality signal even when comparisons across different
image contents are excluded.

\subsection{Severity Ranking Across Source Textures}
\label{sec:supp_texture_analysis}

We rank the 81 pristine source images by the normalized mean Sobel
gradient magnitude of their grayscale versions and divide them into
low-, medium-, and high-texture groups of 27 images each. Defining
texture groups on the pristine images keeps group membership fixed
across distortion types and severity levels. We evaluate the same
KADID-10k dataset using the six-level ranking protocol
in Section~\ref{sec:supp_fixed_content}.

Table~\ref{tab:supp_digs_texture_strata} reports pairwise ranking
accuracy pooled over the 25 distortion types. Across the three
texture groups, accuracy ranges from $77.98\%$ to $79.85\%$,
a spread of $1.87$ percentage points.

\begin{table}[H]
    \centering
    \caption{DIGS$^{*}$ pairwise severity ranking accuracy pooled over
      all 25 KADID-10k distortion types. Each texture group
      contributes 10,125 pairs. }
    \label{tab:supp_digs_texture_strata}
    \footnotesize
    \setlength{\tabcolsep}{3pt}
    \begin{tabular}{@{}lcccc@{}}
        \toprule
        & Low & Medium & High & All \\
        \midrule
        Pooled accuracy & $77.98\%$ & $79.85\%$ & $78.49\%$ & $78.77\%$ \\
        \bottomrule
    \end{tabular}
\end{table}

Table~\ref{tab:supp_digs_texture_srocc} summarizes the Spearman
correlations computed separately for  each texture group. 
The median correlation ranges from $0.829$ to
$0.886$, and at least $84.4\%$ of sequences in each texture group
show a positive correlation between DIGS$^{*}$ and distortion severity.

\begin{table}[H]
    \centering
    \caption{Distribution of within-sequence Spearman correlations
      between DIGS$^{*}$ and severity. Each correlation uses all six
      severity levels. Each texture group contributes 675 sequences
      from 27 source images and 25 distortion types.}
    \label{tab:supp_digs_texture_srocc}
    \small
    \setlength{\tabcolsep}{4pt}
    \begin{tabular}{@{}lccc@{}}
        \toprule
        Source texture & Median $\rho$ & $[Q_1,Q_3]$ & $\rho>0$ \\
        \midrule
        Low    & 0.886 & $[0.429,1.000]$ & 84.4\% \\
        Medium & 0.886 & $[0.500,1.000]$ & 86.7\% \\
        High   & 0.829 & $[0.429,0.943]$ & 87.4\% \\
        \bottomrule
    \end{tabular}
\end{table}

Each severity comparison holds the source image and distortion type
fixed. The results show that DIGS$^{*}$ tracks changes in degradation
within the same image content across all three texture groups,
including sources with little natural texture.

\subsection{Summary}

The VAE comparison shows that diffusion inversion makes image
quality substantially more accessible to the same statistical
readout. EDICT retains nearly the same agreement with human
judgments as DDIM at negligible round-trip reconstruction error,
showing that the quality signal persists under faithful inversion.

On KADID-10k, this signal tracks degradation within the same source
image across all 25 KADID-10k distortion types. For these 
distortions examined by texture group, the response remains
consistent across low-, medium-, and high-texture sources.

Taken together, these results show that the pretrained diffusion
model exposes quality-related variation in the statistics of its
inverted latents. DIGS and DIGS$^{*}$ uses the same statistical readout across
distortion types to produce a single overall quality score for
each image, without requiring a reference image or a distortion
label at inference.

\label{supp:human_study} \begin{figure*}[!t]
    \centering
    \includegraphics[width=\linewidth,height=0.8\textheight,keepaspectratio]{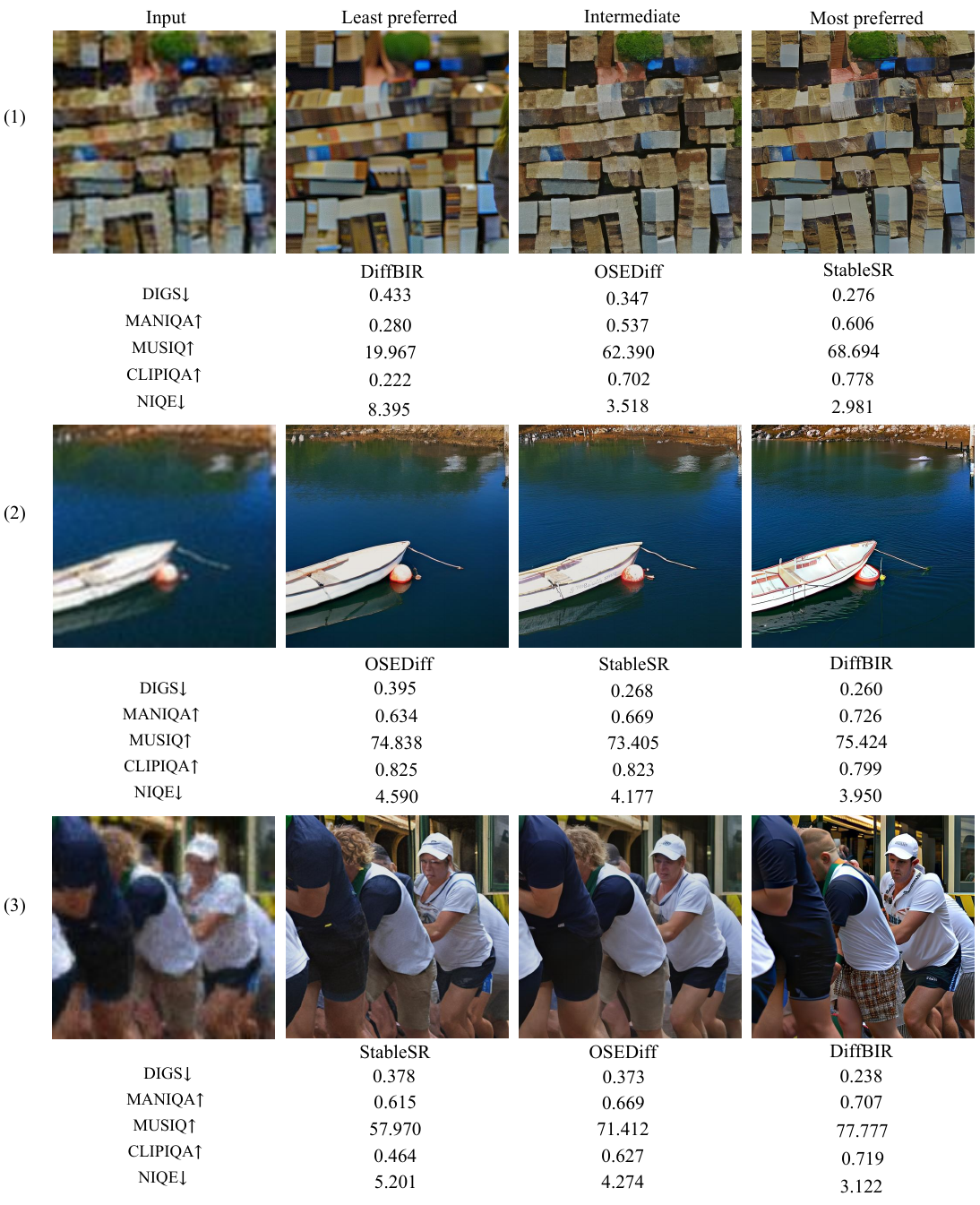}
    \caption{Super-resolution outputs in order of human preference within
    each row, from least to most preferred. The numbers give basic DIGS
    scores (lower indicates higher predicted quality).}
    \label{fig:human_study}
\end{figure*}

\section{Additional Method Details}
\label{supp:method}

We formulate the following statistics independently of development-set performance, computing each measure separately for each image using the full inversion latent. Their definitions remain fixed across all evaluations and hyperparameter selections. Let
$\Omega$ denote its complete spatial grid, with
$N=|\Omega|=HW$.

\subsection{Higher-Order Moment Relationships and Hermite Decomposition}
\label{supp:hermite}

Odd moments respond to asymmetry and tail imbalance, while even moments
reflect the concentration of mass near the center and in the tails.
The third and fifth moments illustrate how moments of the same parity can
share information. Let $u=(z_i-\mu_z)/(\sigma_z+\varepsilon)$ and
$m_k=\mathbb{E}[u^k]$, with the expectation taken over the standardized
coefficients. The fifth probabilists' Hermite polynomial is
\begin{equation}
    H_5(u)=u^5-10u^3+15u.
\end{equation}
Taking expectations gives
\begin{equation}
    m_5 = 10m_3-15m_1+\mathbb{E}[H_5(u)].
\end{equation}
Because the standardized variables are centered, $m_1=0$, and hence
\begin{equation}
    m_5=10m_3+\mathbb{E}[H_5(u)].
\end{equation}
The term $10m_3$ gives the contribution of the third moment, and
$\mathbb{E}[H_5(u)]$ gives the fifth-order residual. This decomposition
applies to the signed moment before $D_{ch}$ takes absolute deviations.

Across 32 latents obtained with 20 inversion steps, $m_3$ and $m_5$
have the same sign in 120 of 128 image--channel observations. Their
Pearson correlation is $0.9355$. On the fixed hash subset, the signs
agree in 60 of 64 observations and the correlation is $0.9597$.
Thus the fifth moment used in $D_{ch}$ reflects both tail behavior
and variation shared with skewness.
\begin{table*}[t]
\centering
\caption{Per-image runtime and peak GPU memory for the DIGS pipeline
and five IQA baselines. Baseline rows report metric inference.}
\label{tab}
\small
\setlength{\tabcolsep}{3.5pt}
\renewcommand{\arraystretch}{1.08}
\begin{tabular}{ccccccc}

\toprule
Method & Stage & Mean (ms) & Median (ms) & Std. (ms)
& Peak memory (GB) & Device \\
\midrule
DIGS&Preprocessing & 25.953 & 18.114 & 19.210 & 6.611 & GPU \\
DIGS&VAE encoding & 157.431 & 145.108 & 49.465 & 9.284 & GPU\\
DIGS&20-step inversion & 1133.361 & 1060.503 & 248.699 & 6.770&GPU \\
DIGS&50-step inversion & 3754.760 & 3718.130 & 443.910 & 6.770 & GPU\\
DIGS& DIGS readout from latent & \textbf{6.581} & \textbf{5.281} & \textbf{2.726} & \textbf{0} & CPU \\
DIGS*& DIGS* readout from latent & 21.600 & 22.120 & 2.130 & \textbf{0} & CPU \\
DIGS&20-step end-to-end & 1359.231 & 1378.865 & 247.715 & 9.284 &GPU and CPU \\

\midrule
NIQE & Metric inference & 19.556 & 19.485 & 0.799
& 0.143 & GPU \\
IL-NIQE & Metric inference & 300.848 & 290.173 & 39.816
& 1.570 & GPU \\
CLIP-IQA & Metric inference & 12.841 & 12.868 & 0.472
& 0.657 & GPU \\
MUSIQ & Metric inference & 18.251 & 15.083 & 8.577
& 0.424 & GPU \\
MANIQA & Metric inference & 126.271 & 126.026 & 0.777
& 2.682 & GPU \\
\bottomrule
\end{tabular}
\end{table*}
\subsection{Channel Whitening}
\label{supp:whitening}

At each spatial location $p\in \Omega$, let
\begin{equation}
    \vz_p=\vz_{:,p}\in\mathbb{R}^{C}
\end{equation}
be the channel vector. Its within-image mean and covariance are
\begin{equation}
    \mu_z=\frac{1}{N}\sum_{p\in\mathcal{\Omega}}\vz_p,
    \qquad
    \Sigma_z=\frac{1}{N}\sum_{p\in\mathcal{\Omega}}
    (\vz_p-\mu_z)(\vz_p-\mu_z)^{\top}.
\end{equation}
Let $\Sigma_z=U\Lambda U^{\top}$ be its symmetric eigendecomposition.
The whitened vector is
\begin{equation}
    \widetilde{\vz}_p=\Sigma_z^{-1/2}(\vz_p-\mu_z),
    \qquad
    \Sigma_z^{-1/2}=U\Lambda^{-1/2}U^{\top}.
\end{equation}
Whitening centers and rescales the channel vectors at their original
spatial locations. We use these vectors to compute horizontal and
vertical differences between neighbors.

\subsection{Gaussian Transport Derivation for Spatial Differences}
\label{supp:transport}

For distributions $P$ and $Q$ on $\mathbb{R}^{C}$, the squared
2-Wasserstein distance is
\begin{equation}
    W_2^2(P,Q)
    =\inf_{\gamma\in\Pi(P,Q)}
      \mathbb{E}_{(u,v)\sim\gamma}\left[\|u-v\|_2^2\right],
\end{equation}
where $\Pi(P,Q)$ contains all couplings with marginals $P$ and $Q$.
We apply this distance to a Gaussian fitted to the spatial differences
in each direction.

At grid location $(i,j)$, the horizontal and vertical differences are
\begin{equation}
    d_{i,j}^{(h)}
      =\frac{\widetilde{z}_{i,j+1}-\widetilde{z}_{i,j}}{\sqrt{2}},
    \qquad
    d_{i,j}^{(v)}
      =\frac{\widetilde{z}_{i+1,j}-\widetilde{z}_{i,j}}{\sqrt{2}}.
\end{equation}
For direction $a\in\{h,v\}$, let $\mathcal{P}_a$ contain the starting
locations of all valid neighboring pairs along that direction, and let
$n_a=|\mathcal{P}_a|$. Under the independent, identity-covariance
reference, division by $\sqrt{2}$ gives each difference identity
covariance. The observed differences have empirical mean and covariance
\begin{equation}
    \mu_a=\frac{1}{n_a}\sum_{p\in\mathcal{P}_a}d_p^{(a)},
\end{equation}
\begin{equation}
    \Sigma_a=\frac{1}{n_a}\sum_{p\in\mathcal{P}_a}
       (d_p^{(a)}-\mu_a)(d_p^{(a)}-\mu_a)^{\top}.
\end{equation}
We approximate the difference distribution in direction $a$ by
$G_a=\mathcal{N}(\mu_a,\Sigma_a)$ and compare it with the reference
$G_0=\mathcal{N}(0,I)$.

For two Gaussian distributions, the squared 2-Wasserstein distance is
\begin{equation}
\begin{aligned}
   & W_2^2\!\left(\mathcal{N}(\mu_1,\Sigma_1), 
                  \mathcal{N}(\mu_2,\Sigma_2)\right) \\
    = &\|\mu_1-\mu_2\|_2^2
  \\
      + &\operatorname{Tr}\!\left(
        \Sigma_1+\Sigma_2
        -2(\Sigma_2^{1/2}\Sigma_1\Sigma_2^{1/2})^{1/2}
      \right), 
\end{aligned}
\end{equation}
where the square roots are the principal positive-semidefinite square
roots. Substituting $\mu_2=0$, $\Sigma_2=I$, $\mu_1=\mu_a$, and
$\Sigma_1=\Sigma_a$ yields
\begin{equation}
\begin{aligned}
    D_a
    &=W_2^2(G_a,G_0)\\
    &=\|\mu_a\|_2^2+
      \operatorname{Tr}\!\left(
        \Sigma_a+I-2\Sigma_a^{1/2}
      \right).
\end{aligned}
\end{equation}
Averaging the two directional distances gives
\begin{equation}
    D_{\mathrm{diff}}=\frac{1}{2}(D_h+D_v).
\end{equation}
Each directional distance retains the cross-channel covariance of the
differences through $\Sigma_a$.

\subsection{Spatial Energy Dependence}
\label{supp:energy}

We rank coefficients across all spatial locations separately for each image and channel, assigning tied values their average rank. For the rank
$r_{c,p}$ at location $p$ in channel $c$, the normal score is
\begin{equation}
    g_{c,p}=\Phi^{-1}\!\left(\frac{r_{c,p}-1/2}{N}\right),
\end{equation}
where $\Phi^{-1}$ is the standard normal quantile function. The energy at
each location is the mean squared normal score across channels,
\begin{equation}
    e_p=\frac{1}{C}\sum_{c=1}^{C}g_{c,p}^{2}.
\end{equation}
This transform preserves the spatial arrangement of the ranks within each
channel.

We use the fixed offset set
\begin{equation}
    \mathcal{D}=\{(1,0),(0,1),(1,1),(1,-1),(2,0),(0,2)\},
\end{equation}
where each offset specifies a row and column displacement. For each
$\delta$, $\mathcal{P}_{\delta}$ contains the starting locations $p$
for which $p+\delta$ remains within the spatial grid. We compute one Pearson
correlation per offset and average the squared correlations,
\begin{equation}
    T_{\mathrm{energy}}
    =\frac{1}{|\mathcal{D}|}\sum_{\delta\in\mathcal{D}}
      \operatorname{Corr}_{p\in\mathcal{P}_{\delta}}
      (e_p,e_{p+\delta})^2.
\end{equation}
Both positive and negative correlations contribute to $T_{\mathrm{energy}}$.
In DIGS$^{*}$, this term captures dependence between energy values at
distinct locations. Offsets with constant energy
follow the same conventions as in the main experiments.

 \subsection{Aggregation of the DIGS$^{*}$ Components}
  \label{supp:aggregation}

 We combine the four components into a single score:
  \begin{equation}
      \mathrm{DIGS}^{*}(\mathbf{x})
      = \log \left(
          D_{\mathrm{marg}} \cdot D_{\mathrm{ch}}
          \cdot \sqrt{D_{\mathrm{diff}} \cdot T_{\mathrm{energy}}}
        \right).
  \end{equation}

  The marginal and channel terms already measure absolute moment
  deviations. A deviation of magnitude $\delta$ therefore contributes
  in proportion to $\delta$. The difference term, by construction,
  averages squared Wasserstein distances. For each direction $a$,
  \begin{equation}
      D_a =\|\mu_a\|_2^2+
      \operatorname{Tr}\!\left(
        \Sigma_a+I-2\Sigma_a^{1/2}
      \right).
  \end{equation}
  Taking $\sqrt{D_{\mathrm{diff}}}$ therefore recovers the
  root-mean-square Wasserstein distance across the two directions.
  Likewise, since $T_{\mathrm{energy}}$ averages squared correlations,
  $\sqrt{T_{\mathrm{energy}}}$ gives the root-mean-square correlation
  magnitude across spatial offsets. The square roots make each
  spatial term scale linearly with its underlying magnitude before
  log aggregation, just as the absolute moment deviations do.

\section{Human Study}

\subsection{Super-Resolution Preference Study}
\label{supp:sr_protocol}

Thirty participants, including men and women from different age groups,
ranked three reconstructions of each DIV2K input~\citep{agustsson2017ntire}
by perceived visual quality. We used the official checkpoints of
OSEDiff~\citep{wu2024one}, StableSR~\cite{wang2024exploiting}, and
DiffBIR~\cite{lin2024diffbir}. Each model reconstructed a
$512\times512$ image from the same $128\times128$ input. For DIGS, we
resized each output to $1024\times1024$, following the KonIQ protocol,
without cropping, enhancement, or color adjustment.

We aggregated the rankings separately for each input using the Borda
count. Each participant awarded 2 points to their first choice, 1 to
their second, and 0 to their third. The output with the highest total
ranked first. The preferred method varies across the three examples in
Figure~\ref{fig:human_study}. In each example, basic DIGS assigns the
lowest score to the first choice and the highest to the last.

\begin{figure*}[t]
    \centering
    \includegraphics[width=1\linewidth]{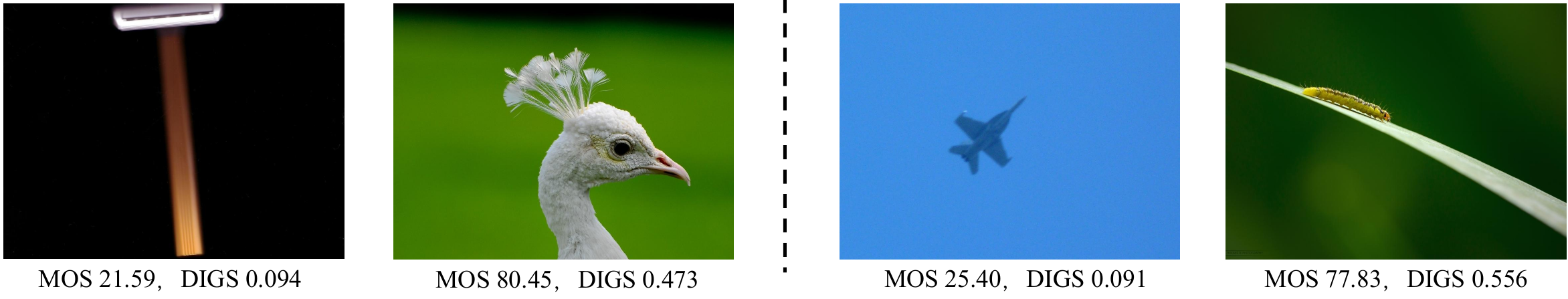}
    \caption{Image pairs ordered by MOS. The numbers give basic DIGS
    scores, for which a lower value indicates higher predicted quality.}
    \label{fig:disagreement}
\end{figure*}

\section{Implementation and Efficiency Details}
\label{supp:implementation}

\subsection{Additional Implementation Details}
\noindent\textbf{Agreement with human quality judgments.}
For the supervised no-reference IQA baselines, we use the officially released weights\footnote{\url{https://github.com/SSL92/hyperIQA}} and weights in PYIQA\footnote{\url{https://github.com/chaofengc/IQA-PyTorch}} trained on KonIQ-10k for each model and evaluate it directly on HRIQ and
SPAQ without target-dataset fine-tuning. On SPAQ, we follow the same evaluation protocol as the original CLIP-IQA study.

For DIGS$^{*}$, We estimate the four components and combine them using the DIGS$^{*}$ formula:
  \begin{equation}
      \mathrm{DIGS}^{*}(\mathbf{x})
      = \log \left(
          D_{\mathrm{marg}} \cdot D_{\mathrm{ch}}
          \cdot \sqrt{D_{\mathrm{diff}} \cdot T_{\mathrm{energy}}}
        \right).
  \end{equation}
  We use the same scoring formula across all benchmark datasets. Lower scores
  indicate better quality. We align the score direction with MOS
  before computing SROCC and PLCC.

\medskip
\noindent\textbf{Image resolution.}
Before diffusion inversion, each image in all the evaluation datasets is resized to a square using bicubic interpolation, with the target resolution of $1024\times1024$ following the resolution of training SDXL. No cropping or padding is applied. For example, the HRIQ images have an original resolution of
$2880\times2160$ and are resized to $1024\times1024$ before inversion.
The resulting square images are then used to obtain the terminal
inversion latents and compute the corresponding DIGS or DIGS$^{*}$ readouts.

\medskip
\noindent\textbf{Comparing inversion coefficients with the Gaussian prior.} In Eqs. (2)–(4), we assess agreement with the Gaussian prior through the distribution of element values. For a fixed image $x$, $q(\hat z_T\mid x)$ denotes the empirical distribution of element values within its single inverted latent tensor. Under the Gaussian prior $\mathcal N(0, I)$, each scalar coefficient has marginal distribution $\mathcal N(0,1)$, which serves as the reference for these values. Accordingly, we use $q(\hat z_T\mid x)\approx\mathcal N(0, I)$ as shorthand for approximate agreement between the empirical distribution of latent element values and the common one-dimensional marginal $\mathcal N(0,1)$ of the Gaussian prior.  To assess this agreement, DIGS characterizes departures from the Gaussian prior by measuring how far the skewness and kurtosis of the latent element values deviate from their standard normal reference values (Eqs. (5)–(6) of the main paper).

\begin{figure*}[t]
    \centering
    \renewcommand{\thesubfigure}{\arabic{subfigure}}

    \begin{subfigure}{\linewidth}
        \centering
        \includegraphics[width=\linewidth,height=118pt,keepaspectratio]{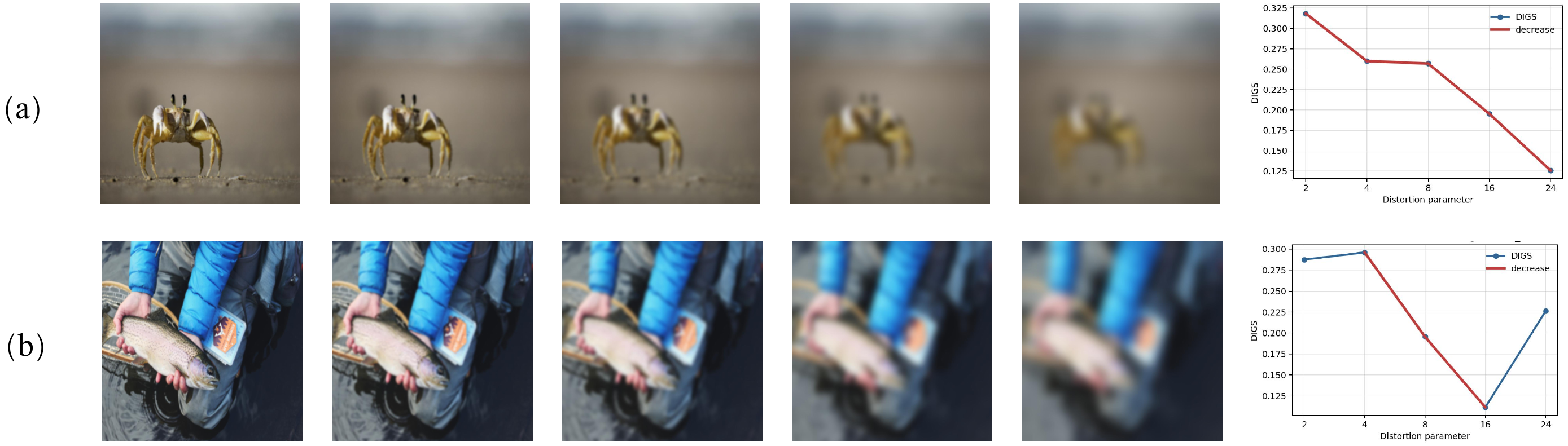}
        \caption{Gaussian blur.}
        \label{fig:blur}
    \end{subfigure}

    \vspace{2mm}

    \begin{subfigure}{\linewidth}
        \centering
        \includegraphics[width=\linewidth,height=118pt,keepaspectratio]{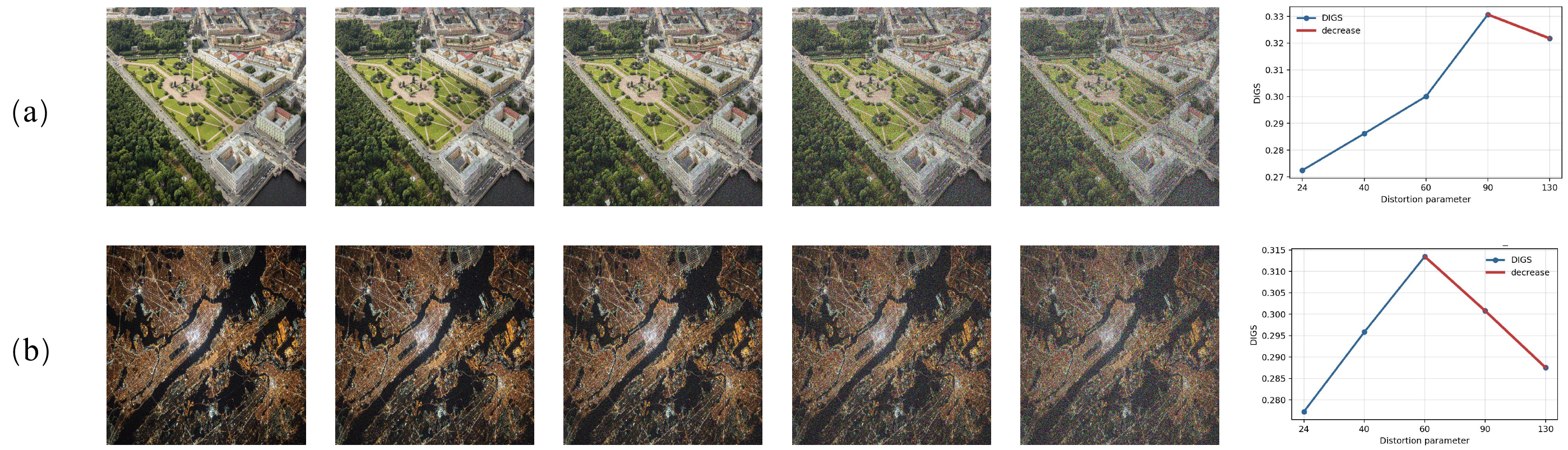}
        \caption{Additive white noise.}
        \label{fig:noise}
    \end{subfigure}

    \vspace{2mm}

    \begin{subfigure}{\linewidth}
        \centering
        \includegraphics[width=\linewidth,height=118pt,keepaspectratio]{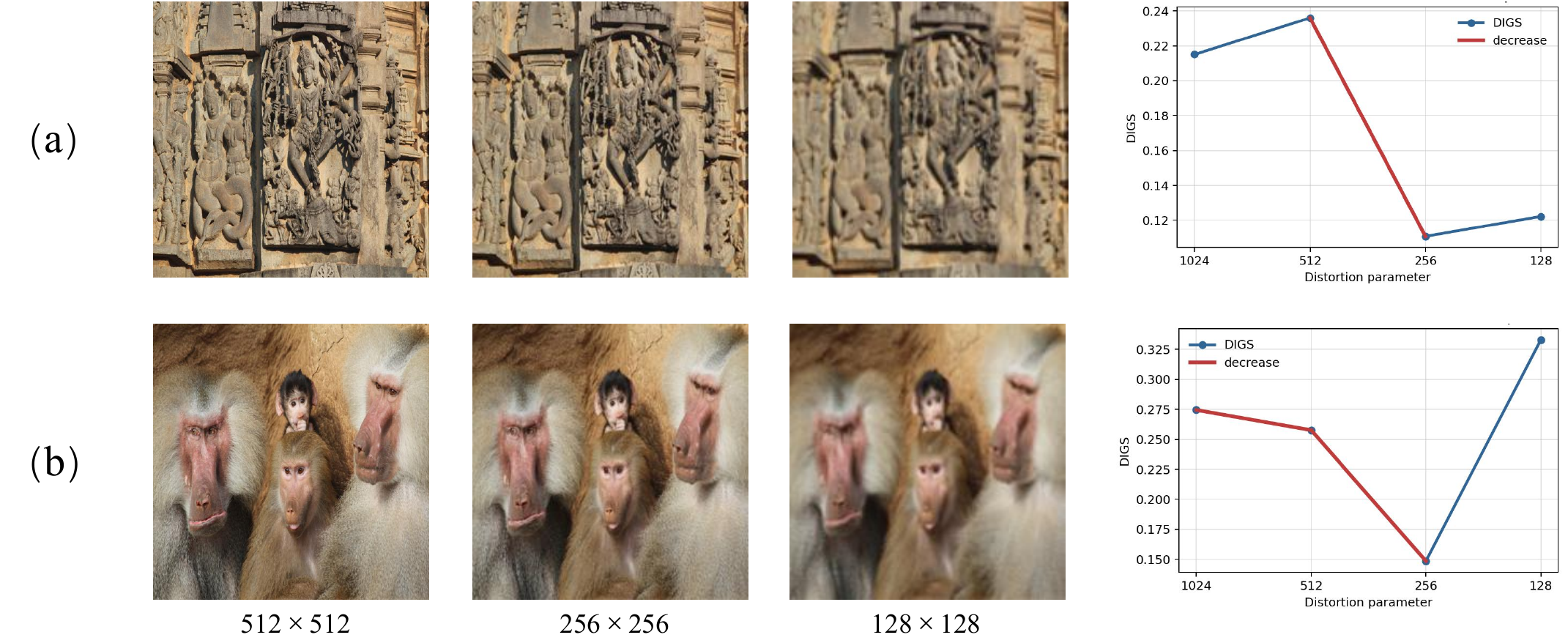}
        \caption{Downsampling.}
        \label{fig:resolution}
    \end{subfigure}

    \caption{Controlled distortions. The left panels show the degraded
    images, and the right panels trace their DIGS responses.}
    \label{fig:FailureCase}
\end{figure*}

\medskip
\noindent\textbf{Inversion-operator and backbone comparisons.}
In the comparison reported in the main text, larger
  $\mathit{MSE}_{\mathrm{i}}$ indicates lower inversion fidelity and
  generally accompanies lower SROCC. Despite this variation,
  DIGS$^{*}$ achieves SROCCs of $0.696$, $0.694$, and $0.651$ with
  DDIM, EDICT, and Euler, respectively. The corresponding readouts
  achieve SROCCs of $0.696$, $0.568$, and $0.450$ with SDXL, DiT, and
  PixelDiT, respectively. These results show that the latent readouts
  retain quality information across the tested operators and backbones.

Across all benchmark datasets, we use a common input-resolution
  protocol and  apply a fixed scoring rule for each metric, DIGS or DIGS$^{*}$, and compute
  SROCC between the direction-aligned per-image scores and MOS
  consistently across all reported comparisons.

  In addition to the state-of-the-art performance in our IQA
  benchmark comparisons, the operator and backbone experiments
  support our central hypothesis: deviations of inverted latents
  from the Gaussian prior reflect the perceived quality of the input
  image. This relationship persists across the tested inversion
  mechanisms and generative models.

\begin{figure*}[t]
    \centering
    \includegraphics[width=1\linewidth]{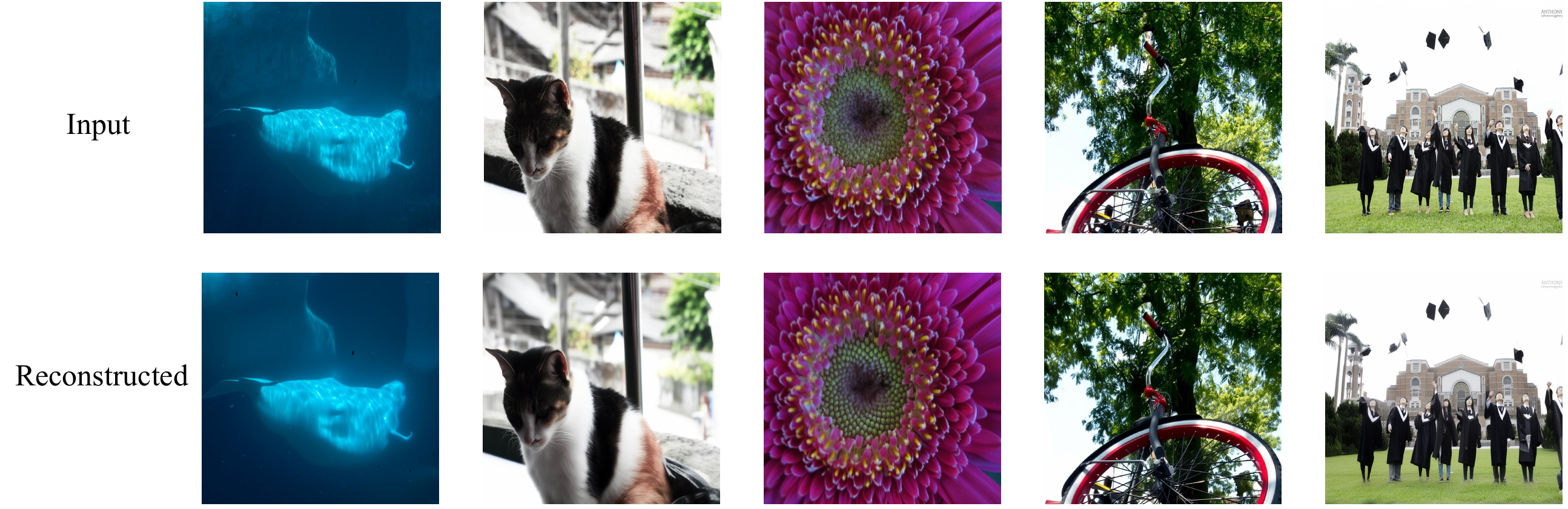}
    \caption{Reconstructions obtained by denoising and decoding each
    image's terminal inversion latent.}
    \label{fig:latent_denoising}
\end{figure*}

\subsection{Statistical Quality Measures in Figure~6}
\label{supp:figure6_measures}
\textit{Figure~6 of the main paper} reports correlations with mean opinion scores
(MOS) on the evaluation subset of KonIQ-10K. Each measure yields one score per image from its
$4\times128\times128$ terminal inversion latent. We compute SROCC and
PLCC across images, using the scores directly for PLCC without fitting
a calibration curve. For basic DIGS, we use $-\mathrm{DIGS}$.

\medskip
\noindent\textbf{Jarque--Bera ($\sqrt{\mathrm{JB}}$).}
Flattening the full inversion latent gives \(N_{\mathrm{coef}}=CHW\) scalar observations with sample skewness \(s\) and Pearson kurtosis \(\kappa\). The image score is
\begin{equation*}
 -\sqrt{\mathrm{JB}},\qquad
 \mathrm{JB}=\frac{N_{\mathrm{coef}}}{6}\left(s^2+\frac{(\kappa-3)^2}{4}\right).
\end{equation*}

\noindent\textbf{Patch WD.}
A $16\times16$ grid partitions the latent into 256 non-overlapping
$4\times8\times8$ patches. For patch $j$, $w_j$ is the one-dimensional
Wasserstein-1 distance between its flattened coefficients and standard
Gaussian samples. The weight $r_j$ is the root mean square after
subtracting each channel's spatial mean $\bar z_{j,c}$ within the patch.
The image score is the negative mean of the weighted distances,
\begin{equation*}
 -\frac{1}{256}\sum_{j=1}^{256}r_j w_j,\qquad
 r_j=\sqrt{\frac{1}{4\cdot8^2}\sum_{c,u,v}(z_{j,c,u,v}-\bar z_{j,c})^2}.
\end{equation*}

\noindent\textbf{Flattened WD.}
For the full latent, $w$ is the one-dimensional Wasserstein-1 distance
between all flattened coefficients and standard Gaussian samples.
The image score is $-w^{1/3}$.

\medskip
\noindent\textbf{Gaussian $W_2$.}
Each of the $N=HW$ spatial locations contributes one four-channel
vector. We fit a Gaussian with empirical mean $\mu$ and population
covariance $\Sigma$ (denominator $n$). Writing $\lambda_i$ for the
eigenvalues of $\Sigma$, the image score is the negative 2-Wasserstein
distance to $\mathcal{N}(0,I_4)$,
\begin{equation*}
 -W_2=-\sqrt{\|\mu\|_2^2+\sum_{i=1}^{4}(\sqrt{\lambda_i}-1)^2}.
\end{equation*}

\noindent\textbf{KL and JS.}
Both divergences use the four-channel vectors at all $N=16{,}384$
spatial locations. We fit $P=\mathcal{N}(\mu,\Sigma)$ using the sample
covariance (denominator $N-1$) and floor its eigenvalues at $10^{-6}$.
With $Q=\mathcal{N}(0,I_4)$, the KL score is $-D_{\mathrm{KL}}(P\|Q)$,
where
\begin{equation*}
 D_{\mathrm{KL}}(P\|Q)=\tfrac12\bigl(\|\mu\|_2^2+\operatorname{tr}(\Sigma)-4-\log\det\Sigma\bigr).
\end{equation*}
For JS, $M=(P+Q)/2$ is the equal-weight mixture of the two Gaussians.
The image score is
\begin{equation*}
 -\tfrac12 D_{\mathrm{KL}}(P\|M)-\tfrac12 D_{\mathrm{KL}}(Q\|M),
\end{equation*}
where we estimate each KL term with 4,096 Sobol samples.

\subsection{Runtime and Memory}
\label{supp:runtime_memory}
\label{supp:timing_protocol}

Table~\ref{tab} summarizes 60 measurements per stage at
$1024\times1024$ and batch size one, excluding model loading and disk
I/O. End-to-end timing starts with a prepared image and includes GPU
VAE encoding, 20 GPU inversion steps, and CPU scoring. Readout timing
starts with the terminal latent in memory.

Once the inversion latent is cached, DIGS and DIGS\(^\ast\) take \(6.581\)~ms and \(21.600\)~ms per image on the CPU, respectively. Basic DIGS has a shorter readout time than the measured baseline inference times. The full 20-step pipeline with the basic DIGS averages \(1.36\)~s and peaks at \(9.284\)~GB of GPU memory. Increasing the inversion from 20 to 50 steps multiplies the mean inversion time by \(3.3\), with an inversion-stage peak of \(6.770\)~GB in both cases. The same latent can be reused for repeated evaluation or different statistical readouts, so encoding and inversion are performed once per image.

\section{Additional Visualizations and Results}
\label{supp:visualizations}  

\subsection{Statistical Comparison}

We compared DIGS* with PyIQA CLIP-IQA using its default five prompt pairs. For each dataset, we drew 20,000 paired bootstrap samples by resampling images with replacement, keeping each image’s MOS and both predictions together. We aligned the score directions with MOS and recomputed the difference (DIGS* minus CLIP-IQA) in SROCC and PLCC for every resample, recalculating ranks for SROCC. We used the centered bootstrap distribution for one-sided tests of whether DIGS* had a higher correlation.

\begin{table}[h]
    \centering
    
    \caption{Paired bootstrap comparison of DIGS$^\ast$ and CLIP-IQA.
    $\Delta$ is the correlation of DIGS$^\ast$ minus that of CLIP-IQA.
    The $p$-values are from one-sided tests based on 20{,}000 paired
    bootstrap resamples per dataset. Bold indicates $p<0.05$.}
    \label{tab:clipiqa_bootstrap}
    \resizebox{\columnwidth}{!}{
    \begin{tabular}{llrrrr}
        \toprule
        Dataset & Metric & DIGS$^\ast$ & CLIP-IQA & $\Delta$ & $p$ \\
        \midrule
        KonIQ-10k & SROCC & 0.696 & 0.685 & 0.011 & \textbf{0.044} \\
                  & PLCC  & 0.698 & 0.685 & 0.013 & \textbf{0.017} \\
        \addlinespace
        HRIQ      & SROCC & 0.729 & 0.725 & 0.004 & 0.417 \\
                  & PLCC  & 0.716 & 0.709 & 0.007 & 0.358 \\
        \addlinespace
        SPAQ      & SROCC & 0.713 & 0.666 & 0.047 & \(\mathbf{<0.001}\) \\
                  & PLCC  & 0.701 & 0.643 & 0.058 & \(\mathbf{<0.001}\) \\
        \bottomrule
    \end{tabular}
    }
\end{table}

DIGS* achieved higher point estimates in all six comparisons. The improvement on KonIQ-10k and SPAQ for both SROCC and PLCC reached significance at the 0.05 level. We further examined pairwise rankings and the complementary information provided by the two metrics. Restricting to image pairs whose MOS differs by more than 0.5 (451,533 of 625,320 pairs), DIGS$^{*}$ ranks the pair in the correct order in 83.85\% of cases, compared with 83.23\% for CLIP-IQA (difference $+0.63$ percentage points). Of the pairs with a clear MOS gap, 324,204 were ranked correctly by both metrics, 54,416 only by DIGS$^{*}$, 51,589 only by CLIP-IQA, and 21,324 by neither. The difference remains positive across thresholds: the difference is $+0.39$, $+0.63$, $+0.77$, and $+1.00$ percentage points at MOS-gap thresholds of 0.25, 0.5, 0.75, and 1.0. The two metrics nevertheless carry different information. The Spearman correlation between DIGS$^{*}$ and CLIP-IQA is only $0.61$. After controlling for CLIP-IQA, DIGS$^{*}$ retains a partial Spearman correlation of $0.526$ with MOS ($p<10^{-79}$). Adding DIGS$^{*}$to a linear regression of MOS on CLIP-IQA raises $R^{2}$ from $0.502$ to $0.644$ ($F(1,1117)=444.9$, $p<10^{-82}$). As an analysis of complementarity rather than a proposed metric, a 10-fold cross-validated linear combination of the two scores reaches SROCC/PLCC of 0.811/0.801, compared with 0.725/0.709 for CLIP-IQA alone. These results indicate that DIGS$^{*}$ provides quality information that CLIP-IQA does not capture, and that the two metrics are complementary. DIGS$^{*}$ obtains this information from the statistics of the inversion latent, without a language prompt or any quality-specific fitting, which offers a perspective on image quality distinct from vision--language representations.

\subsection{Examples of Disagreement with MOS}
\label{supp:mos_examples}

In each pair in Figure~\ref{fig:disagreement}, basic DIGS assigns the
lower score to the image with the lower MOS, reversing the human
preference order.

\subsection{Nonmonotonic Responses to Controlled Distortions}
Figure~\ref{fig:FailureCase} shows examples in which DIGS does not
increase monotonically with distortion severity. From left to right,
blur and additive white noise increase in panels~\subref{fig:blur}
and~\subref{fig:noise}, respectively, and image resolution decreases
in panel~\subref{fig:resolution}.

\subsection{Denoising the Inverted Latent}
\label{supp:latent_denoising}

The reconstructions in Figure~\ref{fig:latent_denoising} retain the
scene content, object layout, and distinctive details of the inputs.
These examples show which image-specific features remain recoverable
from the terminal latent.

\subsection{Applications to Video Frames}

\begin{figure}[!htbp]
  \centering

  \includegraphics[width=\linewidth]{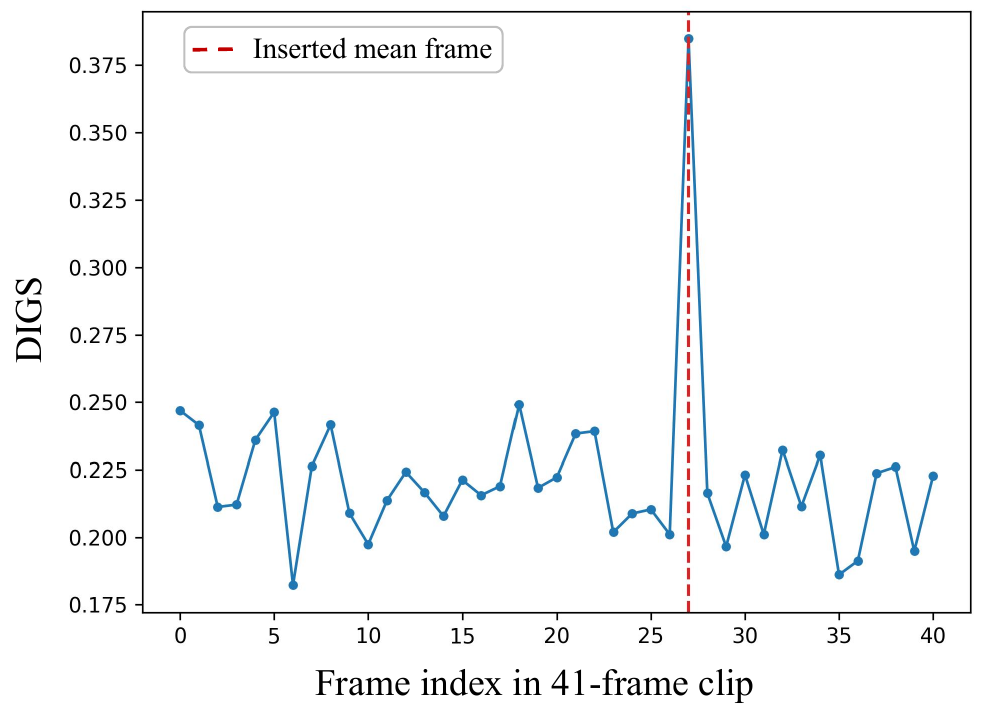}
  \caption{Frame-wise DIGS scores for one 41-frame DAVIS sequence.
  The dashed line marks the inserted frame.}
  \label{fig:20frames}

\end{figure}

We took 20 clips of 40 frames each from
DAVIS~\citep{perazzi2016benchmark}. In each clip, we averaged 20
neighboring frames and inserted the result as a new frame, yielding
41 frames. We cropped each frame to $1024\times1024$ and computed DIGS independently. In the example in Figure~\ref{fig:20frames},
the inserted frame scores higher than its temporal neighbors, producing
a local peak at the blur event without temporal supervision.





\subsection{Comparison of Marginal Reference Distributions}
  \label{supp:marginal_references}

  We compare the diffusion model's standard Gaussian prior with Laplace,
  logistic, and uniform references on KonIQ-10K. All four references have
  zero mean and unit variance. For each image, we use the same inversion
  latent across references.

  \subsubsection{Marginal Distribution Fit}

  For each reference $R$, we measure the absolute gap between the image's
  Pearson kurtosis $\kappa$ and the reference kurtosis $\kappa_R$. We also
  compute the one-dimensional Wasserstein-1 distance between the
  standardized coefficients and $R$.

  \begin{table}[h]
  \centering
  \caption{Marginal fit on KonIQ-10K. The last two columns average
  per-image discrepancies. Smaller values indicate closer agreement.}
  \label{tab:supp_marginal_references}
  \small
  \begin{tabular}{@{}lrrr@{}}
  \toprule
  Reference & $\kappa_R$ & Mean $|\kappa-\kappa_R|$ & Mean $W_1$ \\
  \midrule
  Gaussian & 3.0 & \textbf{0.2069} & \textbf{0.0264} \\
  Laplace  & 6.0 & 3.2040 & 0.1638 \\
  Logistic & 4.2 & 1.4044 & 0.0787 \\
  Uniform  & 1.8 & 0.9960 & 0.1385 \\
  \bottomrule
  \end{tabular}
  \end{table}

  Table~\ref{tab:supp_marginal_references} shows that the Gaussian
  reference provides the closest marginal fit under both measures.

  \subsubsection{Image Quality Correlations}

  For each reference distribution, we align the components of DIGS$^{*}$
  with that distribution including  Laplace, Logistic, and Uniform reference. In detail,  we substitute its kurtosis target in $D_{\mathrm{marg}}$ and its inverse CDF in $T_{\mathrm{energy}}$ . We compute SROCC and direct PLCC with the mean opinion scores  in KonIQ-10k dataset with exactly the same scoring formula.

  \begin{table}[h]
  \centering
  \caption{SROCC and direct PLCC for DIGS$^{*}$ on KonIQ-10K.}
  \label{tab:supp_reference_iqa}
  \small
  \begin{tabular}{@{}lrr@{}}
  \toprule
  Reference & SROCC &  PLCC \\
  \midrule
  Gaussian & \textbf{0.696} & \textbf{0.698} \\
  Laplace  & 0.440 & 0.437 \\
  Logistic & 0.471 & 0.468 \\
  Uniform  & 0.471 & 0.475 \\
  \bottomrule
  \end{tabular}
  \end{table}

  Table~\ref{tab:supp_reference_iqa} shows that the Gaussian reference
  yields the highest SROCC and direct PLCC among the four references.
\else
\makeatletter
\appto\@maketitle{%
    \vspace{-2mm}
    \begin{minipage}{\textwidth}
        \centering
        \includegraphics[width=\linewidth]
            {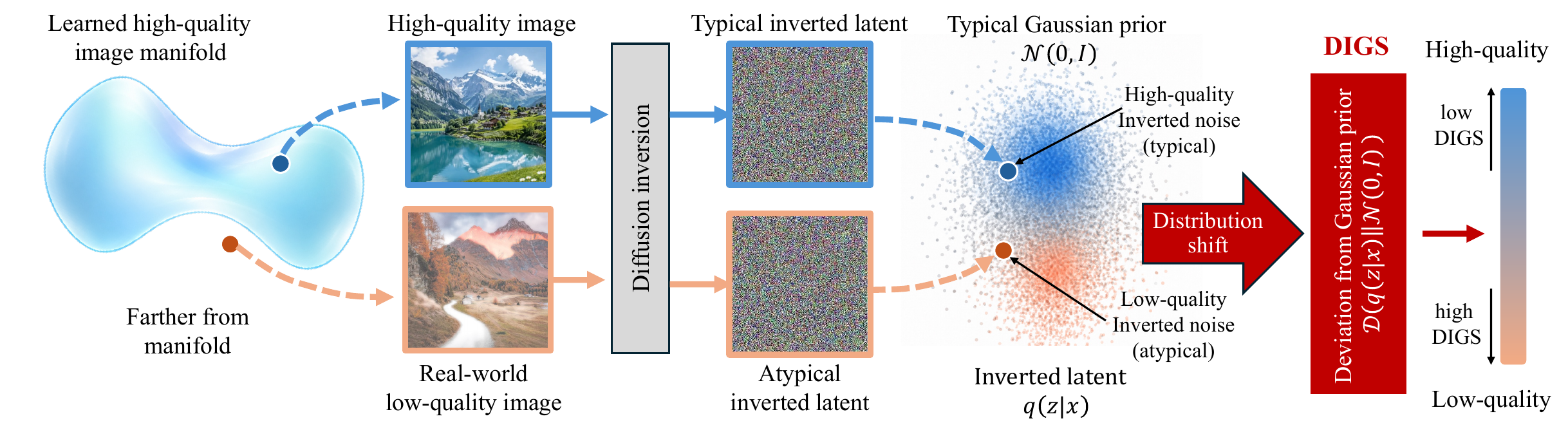}
        \par
        \includegraphics[width=\linewidth]
            {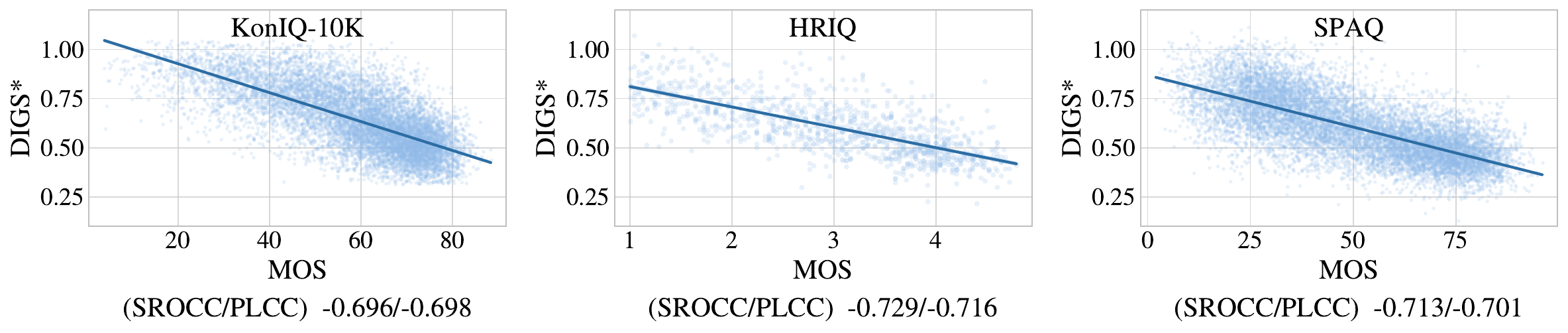}
        \vspace{-2mm}
        \captionof{figure}{
            (Top) Diffusion inversion reveals image--prior compatibility. High-quality images tend to invert to more typical Gaussian latents, whereas real-world low-quality images yield more atypical ones. (Bottom) DIGS$^{*}$ correlates with Human Quality Judgments and exhibits a clear monotonic correlation with MOS.
        }
        \label{fig:teaser}
    \end{minipage}

    \vspace{10pt}
}
\makeatother
\maketitle
    
    

\begin{abstract}

Diffusion models learn to generate natural images by transforming Gaussian noise into samples from a complex image distribution. While previous studies mainly exploit this forward generation process, we ask whether the inverse trajectory can reveal information about the observed image itself.
We discover that diffusion inversion provides a measurable signal of observation–prior compatibility: high-quality images that better agree with the learned image distribution tend to recover terminal latents with Gaussian-like statistics, whereas low-quality images induce increasingly atypical latent distributions. Based on this finding, we introduce Diffusion Inversion Gaussianity Score (DIGS), a training-free measure that evaluates image quality by quantifying the deviation of inversion latents from the intrinsic Gaussian prior. 
Beyond marginal statistics, we further characterize channel-wise and spatial deviations to obtain DIGS$^{*}$. Extensive experiments demonstrate that diffusion inversion statistics correlate strongly with human perceptual judgments across authentic and synthetic distortions and achieve \textbf{state-of-the-art (SOTA)} performance among training-free no-reference image quality assessment methods, without reference images, or additional training. Our results reveal diffusion inversion as a new measurement space for probing how observations interact with learned generative priors.
\end{abstract}

\begin{figure*}[!t]
    \centering
    \includegraphics[width=1\linewidth]{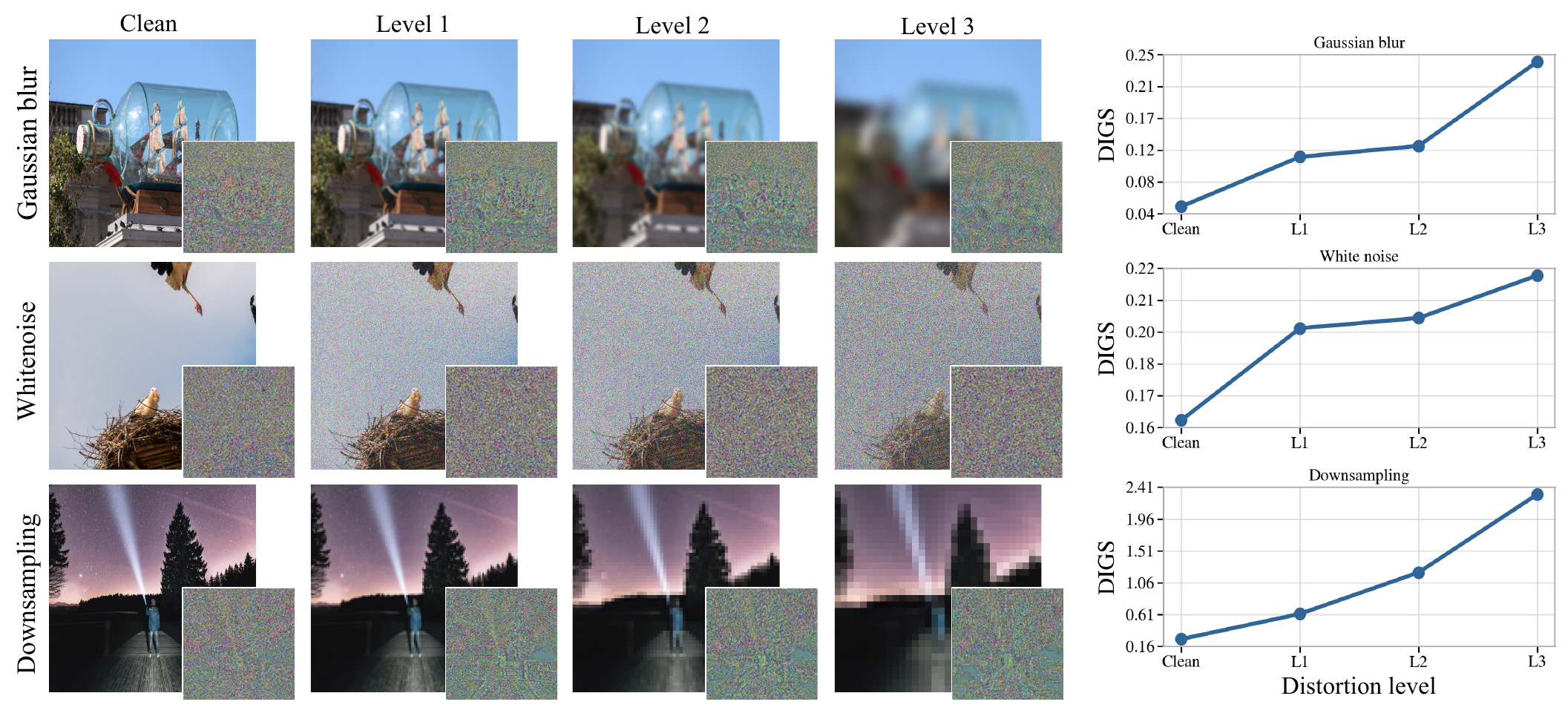}
    
    \caption{Illustration of DIGS monotonicity for different degradations.}
    \label{fig:monotonicity}
\end{figure*}

\vspace{-4mm}    

\vspace{-3mm}
\section{Introduction}
\vspace{-1mm}
\label{sec:introduction}
Diffusion models \citep{sohl2015deep, rombach2022high,song2020ddim, ho2020denoising, song2020score} have emerged as powerful generative models by learning a transformation between a simple Gaussian prior and the complex distribution of natural images. 
Most existing studies \citep{dhariwal2021adm, song2020ddim} focus on the forward generation process, investigating how meaningful images are synthesized from random noise. 
However, the inverse direction remains largely unexplored:

\textit{Can the Gaussianity of diffusion inversion noise reveal the compatibility between an image and a learned generative prior?}

Diffusion inversion \citep{wallace2023edict, karras2022edm} has been widely studied for reconstruction \citep{ zeng2025inverting, garibi2024renoise}, editing \citep{mokady2023null,dong2023prompt}, and personalization \citep{xing2025inv}, where the recovered latent is mainly used as an intermediate representation. 
Recent studies \citep{staniszewski2026taba} investigated the relationship between inversion noise and image representations, revealing that smooth image areas have less diverse noise. 
However, whether such statistical deviations carry meaningful information about the compatibility between an image and the learned generative prior remains unexplored.
In this work, we investigate a different perspective: whether the statistical properties of inverted noise itself provide information about how an image is explained by a pretrained generative model. 
Rather than treating inversion as only a latent recovery procedure, we study it as a measurement process for probing image--prior compatibility.

We discover that the Gaussianity of diffusion inversion noise provides a measurable signature of this compatibility. 
Images that better align with the learned image distribution tend to produce inversion noise with statistics closer to the intrinsic Gaussian prior, whereas degraded images induce increasingly atypical latent distributions, as shown in Figure \ref{fig:teaser}. 
This suggests that diffusion inversion preserves not only image content information, but also statistical traces of how an observation agrees with the learned generative prior.

Based on this observation, we hypothesize that:
\[
\textit{Image--prior mismatch}
\leftrightarrow
\textit{Inversion Gaussianity mismatch}
\]
Importantly, this does not assume that generative-prior compatibility is identical to human perception. 
Instead, we investigate whether inversion Gaussianity provides a consistent statistical signal associated with perceptual quality across diverse image distributions.

We study this phenomenon through no-reference image quality assessment (IQA). 
Unlike existing approaches \citep{mittal2012niqe, golestaneh2022tres, ke2021musiq} that learn quality predictors from human annotations or rely on external natural-image statistics, we ask whether a pretrained diffusion model already contains an intrinsic statistical reference that inversion can access. 
In this view, IQA serves as a testbed for evaluating whether diffusion inversion can reveal meaningful relationships between observations and generative priors.

Based on this discovery, we introduce \textbf{Diffusion Inversion Gaussianity Score (DIGS)}, a training-free measure that quantifies image--prior compatibility through the deviation of inversion noise from the Gaussian prior. 
We further develop {DIGS$^*$} by incorporating complementary channel-wise and spatial statistics to capture richer structures beyond marginal Gaussianity.
Extensive experiments demonstrate that inversion Gaussianity consistently correlates with human perceptual judgments in Figure \ref{fig:teaser}, and remains effective under different inversion settings and diffusion backbones. 
Across different distortion types, DIGS consistently captures progressive deviation from the diffusion prior, as shown in Figure \ref{fig:monotonicity}.
\begin{figure*}[!t]
    \centering
    \includegraphics[width=1\linewidth]{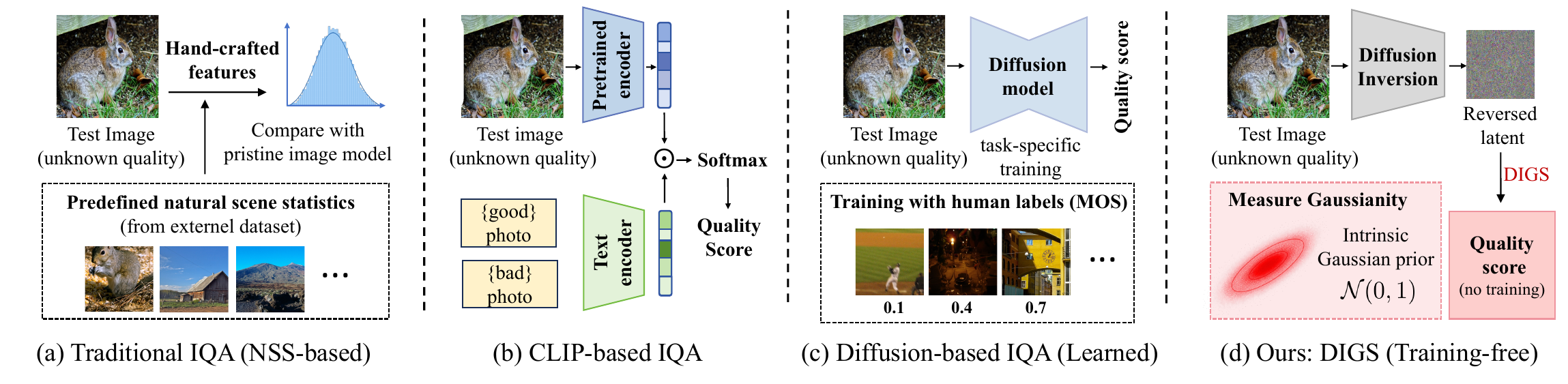}
    
    \caption{Comparisons of different no-reference IQA.}
    \label{fig:comp_IQA}
\end{figure*}
Our contributions are summarized as follows: 

\begin{itemize}[leftmargin=0.4cm]
    \item We reveal a previously unexplored property of diffusion inversion: the Gaussianity of recovered noise provides a statistical signature of image--prior compatibility.
    \item We propose DIGS, a \textbf{training-free and no-reference} quality signal that uses diffusion inversion noise as a probe of generative-prior compatibility. DIGS also supports interpretable local quality assessment and patch-wise quality visualization.
    \item We develop DIGS$^*$ by incorporating channel-wise and spatial statistics, showing that compatibility information exists beyond marginal Gaussianity.
    \item Through extensive experiments, we demonstrate that diffusion inversion provides a new perspective for understanding the relationship between observations and learned generative priors.
\end{itemize}

\section{Related Work}
\label{sec:related work}

No-reference image quality assessment (NR-IQA) aims to estimate perceptual quality without access to pristine reference images. 
Figure~\ref{fig:comp_IQA} and Table \ref{tab:method_comparison} summarizes the NR-IQA paradigms and highlights the difference between existing approaches and our training-free measurement perspective.

\noindent\textbf{Natural-scene statistics.}
Natural-scene-statistics (NSS) methods treat distortion as a disruption of regularities in natural imagery. BRISQUE describes locally normalized luminance statistics and learns their mapping to human opinion scores~\cite{mittal2012brisque}. NIQE removes this quality-label training by fitting a multivariate Gaussian to features from pristine natural images and measuring the distance of a test image from that model~\cite{mittal2012niqe}. IL-NIQE expands this idea with richer cues and local modeling~\cite{zhang2015ilniqe}, whereas PIQE (introduced as PIQUE) discards the external natural-image model and scores perceptually active blocks using fixed rules~\cite{venkatanath2015pique}. This statistical perspective has also been extended through alternative spatial, frequency-domain, and multi-scale descriptors~\cite{moorthy2010biqi, moorthy2011diivine, saad2012bliinds, ye2012cornia, xue2014gmlog, xu2016hosa}. Across these
variants, statistical BIQA has become increasingly independent of annotated distortions, but still remains dependent on its underlying assumptions: the descriptors, pristine corpus, region selection, and the 
thresholds still determine what the metric can detect.

\noindent\textbf{Frozen foundation-model readouts.}
Foundation models replace handcrafted naturalness with knowledge acquired through large-scale pretraining. Related foundation-model approaches derive quality signals from pretrained visual, semantic, or multimodal representations~\cite{kang2014cnniqa, zhang2018dbcnn, pan2022vcrnet, zhang2023liqe}. 
Built on CLIP's image--language representation~\cite{radford2021clip}, CLIP-IQA \cite{wang2023clipiqa} scores an image against paired quality antonyms while keeping the base model frozen and requiring no IQA-specific fitting. Its CLIP-IQA+ variant instead learns the prompts from quality annotations, illustrating that a frozen prior and a training-free readout are distinct choices. The language-defined axis also mixes low-level appearance with semantic and aesthetic information. CLIP-IQA therefore scores directly from a general prior, but it does not measure how an image relates to a generative noise distribution.

\begin{table*}[!t]
\centering
\caption{Comparison of DIGS with existing IQA paradigms.}
\label{tab:method_comparison}

\renewcommand{\arraystretch}{1.15}
\setlength{\tabcolsep}{4pt}

\renewcommand{\tabularxcolumn}[1]{m{#1}}
\begin{tabularx}{\textwidth}{
    >{\raggedright\arraybackslash}m{0.22\textwidth}
    >{\centering\arraybackslash}X
    >{\centering\arraybackslash}X
    >{\centering\arraybackslash}X
    >{\bfseries\centering\arraybackslash}X
}
\toprule
\textbf{\makecell[l]{Method category}}
&
\makecell[c]{Traditional IQA\\(NSS-based)}
&
\makecell[c]{CLIP-based IQA}
&\makecell[c]{Diffusion-based IQA\\(Learned)}
& \textbf{\makecell[c]{Ours: DIGS\\(Training-free)}}
\\[-1mm]
\midrule

Main idea & Hand-crafted image statistics & Vision-language priors &
Train or adapt diffusion model
& Inversion latent atypicality
\\


\makecell[l]{Requires pristine\\reference set}
&
\makecell[c]{\yes\\(for statistics fitting)}
&
\no
&
\no
&
\bno
\\

Requires training
&
\no
&
\no
&
\yes
&
\bno
\\Reference distribution & External natural image model & CLIP semantic embedding space & Learned diffusion representations & Intrinsic Gaussian prior\\

\bottomrule
\end{tabularx}

\end{table*}

\noindent\textbf{Diffusion priors for learned IQA.}
Recent BIQA methods exploit diffusion models as richer task representations. DP-IQA extracts multi-level U-Net features at a fixed timestep and trains adapters, a quality decoder, and a regressor~\cite{fu2024dpiqa}; and LGDM guides latent denoising to obtain multi-scale, multi-timestep hyperfeatures before fitting a quality regressor~\cite{saini2025lgdm}. A related direction makes denoising itself quality-oriented: PFD-IQA learns a feature-space diffusion process from the pseudo-features and labels of an IQA teacher~\cite{li2025pfdiqa}, while DiffV2IQA trains a restoration model from distorted--reference pairs and uses its outputs in a supervised quality network~\cite{wang2025diffv2iqa}. Further
learned IQA methods have similarly explored denoising features,
generative priors, and restoration trajectories as perceptual quality signals~\cite{sang2025genaiiqa, babnik2024ediffiqa}. Despite their differing designs, these diffusion-based methods generally require quality labels, teachers, paired data, or other forms of task-specific learning. They thus address how to \emph{learn} an IQA predictor around a diffusion prior, leaving open whether the diffusion representation itself admits a fixed statistical readout.

Taken together, existing no-reference IQA paradigms rely on external natural-image statistics, indirect quality cues from pretrained representations, or task-specific predictors learned with quality supervision. In contrast, DIGS uses the intrinsic Gaussian prior of a frozen diffusion model as its reference and assesses image quality through the statistical atypicality of the terminal inversion latent. It requires neither a pristine reference set nor task-specific training which provides a fully no-reference and training-free quality measure.

\section{Diffusion Inversion Gaussianity Score}
\label{sec:methodology}

\subsection{Motivation}
\label{sec:motivation}
Diffusion models establish a remarkable correspondence between a simple Gaussian prior and the complex distribution of natural images. 
Given a diffusion model trained predominantly on high-quality (HQ) natural images, the diffusion model learns a mapping Gaussian noise $p_{\mathrm{noise}}(\vz)$ to the distribution of high-quality natural images $p_{\mathrm{HQ}}(\vx)$:
\begin{equation}
    p_{\mathrm{noise}}(\vz) \longrightarrow
    p_{\mathrm{HQ}}(\vx),
\end{equation}
This observation raises an intriguing question:
\emph{if Gaussian noise is naturally associated with high-quality images through the learned diffusion process, what noise will be recovered when we invert a real-world low-quality image?}

For an HQ image $\vx^{\mathrm{HQ}}$ that is well aligned with the learned image distribution, diffusion inversion approximately reverses the generative trajectory to get $\hat{\vz}^{\mathrm{HQ}}_T$.

The recovered latent is expected to remain in a typical region of the Gaussian prior, as shown in Figure \ref{fig:teaser},
\begin{equation}
    q
    \left(\hat{\vz}^{\mathrm{HQ}}_T \mid \vx^{\mathrm{HQ}}\right)
    \approx
    \mathcal{N}(\mathbf{0},\mathbf{I}).
\end{equation}
Here, $q(\hat z_T\mid x)$ denotes the empirical distribution of element values within the single latent tensor obtained by inversion of $x$. Real-world low-quality (LQ) images, however, may exhibit unknown degradations
that make their statistics deviate from the HQ distribution learned by the diffusion model. 
For an LQ observation $\vx^{\mathrm{LQ}} \not\sim p_{\mathrm{HQ}}(\vx)$,
the recovered latent may be pushed toward a less typical region of the prior space:
\begin{equation}
    q
    \left(\hat{\vz}^{\mathrm{LQ}}_T \mid \vx^{\mathrm{LQ}}\right)
    \not\approx
    \mathcal{N}(\mathbf{0},\mathbf{I}).
\end{equation}

When an input image becomes less compatible with the learned HQ image distribution, this mismatch is reflected in the statistical atypicality of its inverted noise.

\begin{figure*}[!t]
    \centering
    \includegraphics[width=1\linewidth]{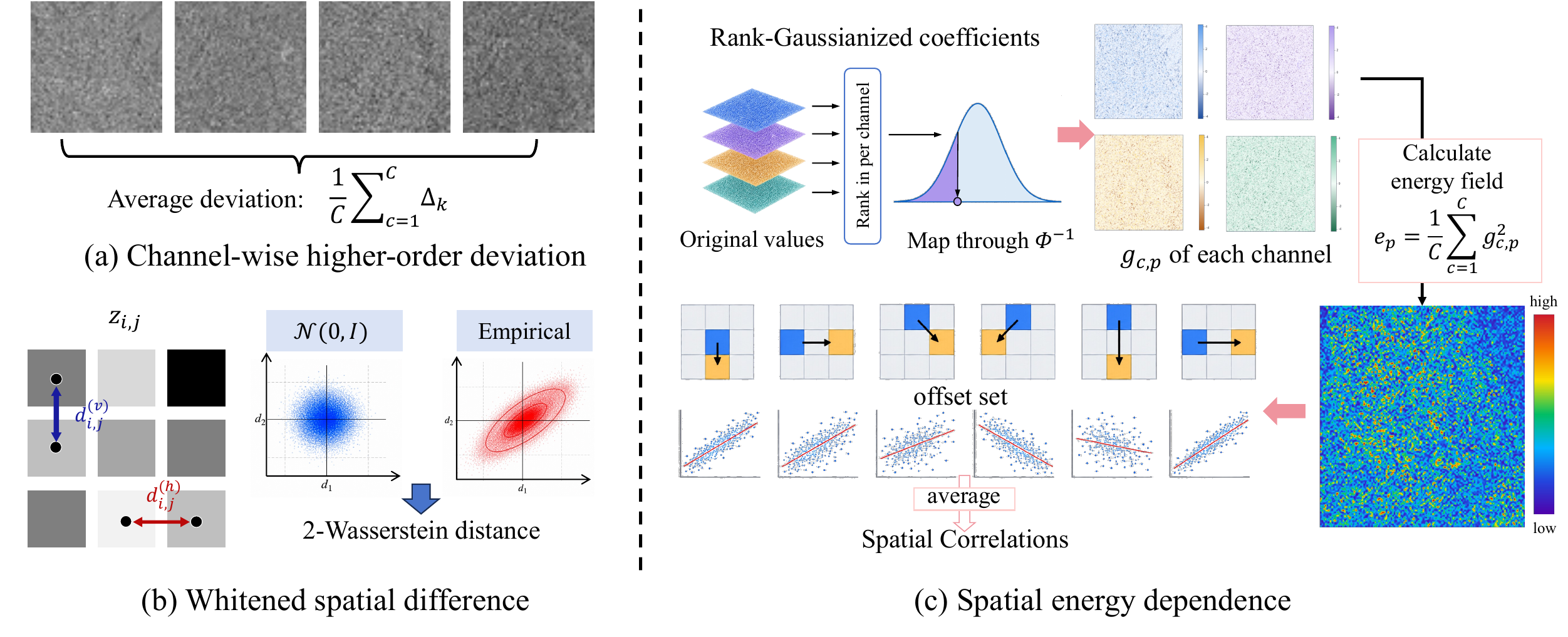}
    \caption{Computation pipeline of DIGS\(^*\) from inversion latents, capturing marginal, channel-wise, and spatial quality-related statistics.}
    \label{fig:digs2}
\end{figure*}

Based on this insight, we introduce the \textbf{Diffusion Inversion Gaussianity Score (DIGS)}, which quantifies the discrepancy between the distribution of an inverted latent and the Gaussian prior:
\begin{equation}
    \mathrm{DIGS}(\vx)
    =
    \mathcal{D}
    \left(
        q(\hat{\vz}_T | \vx),
        \gN(\vzero,\mI)
    \right),
\end{equation}
where $\mathcal{D}(\cdot,\cdot)$ measures the statistical deviation from the standard Gaussian prior.
Accordingly, an HQ image is expected to produce a more typical inverted latent and hence a smaller DIGS,
whereas an LQ image tends to induce a more atypical inverted latent.


Importantly, DIGS does not assume any specific degradation model. 
Instead of explicitly identifying whether an image suffers from blur, noise, compression, or other distortions, it asks a more fundamental question:
\emph{how naturally can this observation be explained by the Gaussian-to-HQ-image correspondence learned by the diffusion model?}
This turns diffusion inversion from a reconstruction tool into a probe of image quality, enabling quality assessment directly through the statistics of the recovered generative noise.

\subsection{DIGS: Marginal Gaussianity}
\label{sec:marginal_gaussianity}

Motivated by our hypothesis, we first characterize inversion atypicality through the standardized marginal distribution of latent coefficients. This captures deviations in distributional shape from the Gaussian prior while removing per-image location and scale effects.

Let \(\vz\in\mathbb{R}^{C\times H\times W}\) denote the terminal inversion latent, and let $\mu_{z}$ and $\sigma_{z}$ denote its empirical
mean and standard deviation. 
We define the 
absolute deviation from the Gaussian reference as
\begin{equation}
\begin{aligned}
    \Delta_k(\vz) = \left| \frac{1}{n}\sum_{i=1}^{n}
       \left(
           \frac{z_i-\mu_{z}}
                {\sigma_{z}+\varepsilon}
       \right)^k - m_k^{\mathcal{N}} \right|,
\end{aligned}
\label{eq:moment_deviation}
\end{equation}
where $m_k^{\mathcal{N}}$ denotes the $k$-th moment of $\mathcal{N}(0,1)$. We use $\varepsilon=10^{-12}$ throughout for numerical stability.

The basic score uses the third and fourth orders.
Skewness measures distributional asymmetry, whereas Pearson
kurtosis measures the fourth central moment relative to the
squared variance. Their Gaussian reference values are $m_3^{\mathcal{N}}=0$ and $m_4^{\mathcal{N}}=3$.
\begin{equation}
    \mathrm{DIGS}(\vx)
    = D_{\mathrm{marg}}
    = \Delta_3(\vz)+\Delta_4(\vz).
    \label{eq:experimental_digs}
\end{equation}
A lower DIGS indicates closer agreement with the standard-Gaussian marginal moments and is empirically associated with higher perceptual quality, refer to Figure \ref{fig:marginal}. 

\begin{figure}[!htbp]
  \includegraphics[width=\linewidth]{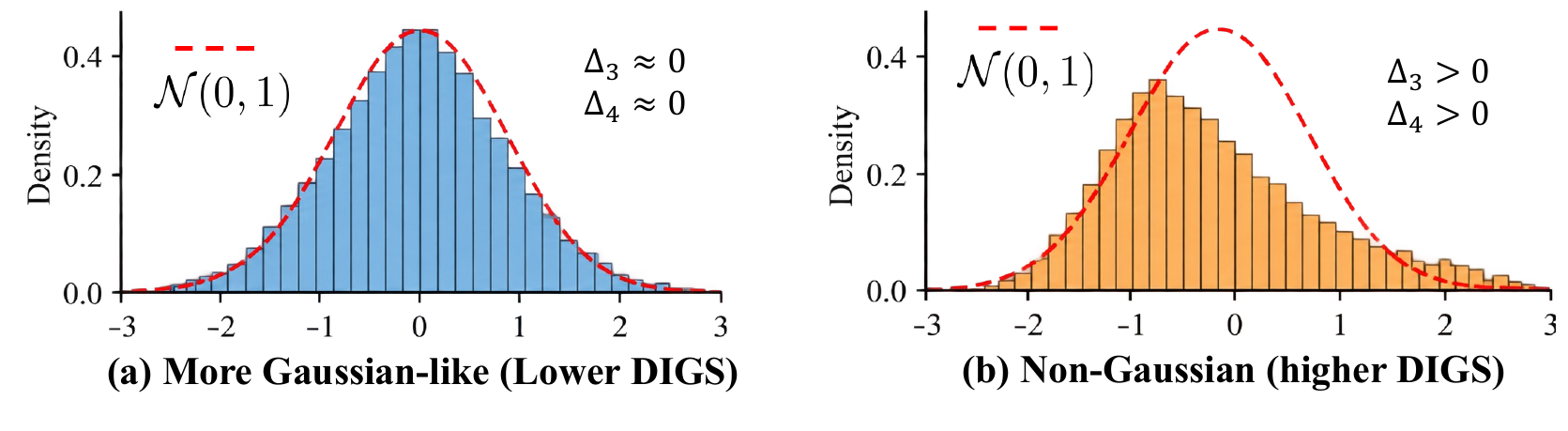}
  
  \caption{Marginal Gaussianity of inversion latents.}
  \label{fig:marginal}
  
\end{figure}

\subsection{Higher-Order and Spatial Statistics}
\label{sec:additional_statistics}
DIGS provides a moment-based characterization of marginal Gaussianity through deviations in skewness and kurtosis from their Gaussian reference values. 
However, marginal statistics ignore channel identity and spatial organization in the inversion latent. We therefore introduce complementary higher-order and spatial statistics to capture these remaining structures, as shown in Figure \ref{fig:digs2}.
\vspace{-2mm}
\paragraph{Channel-wise higher-order deviation.}
To preserve this information, we characterize higher-order deviations of each latent channel independently and aggregate them across channels.
Given the \(c\)-th latent channel $\vz_c$, we measure the channel-wise higher-order deviation as
\begin{equation}
    D_{ch}=\frac{1}{C}\sum\nolimits_{c=1}^{C}\Delta_k(\vz_c).
    \label{eq:fifth_order}
\end{equation}

In our implementation, we use a higher-order moment (with \(k=5\)) beyond skewness and kurtosis to capture channel-specific tail deviations. The absolute deviation avoids cancellation among channels with different directions of distributional asymmetry.

\vspace{-2mm}

\paragraph{Whitened spatial differences.}
Since diffusion inversion preserves local spatial structures, we further measure whether neighboring latent differences remain consistent with the Gaussian difference prior.
Specifically, we first whiten latent features $\tilde{\vz}_p$ across channels within the selected region $p$ and obtain $\tilde z_p$.
For each spatial direction $a\in \{h,v\}$, the normalized neighboring difference is $d_{i,j}^{(h)}
      =\frac{\widetilde{z}_{i,j+1}-\widetilde{z}_{i,j}}{\sqrt{2}},
    d_{i,j}^{(v)}
      =\frac{\widetilde{z}_{i+1,j}-\widetilde{z}_{i,j}}{\sqrt{2}}$.
Under independent standard Gaussian assumptions, $d_p^{(a)}$ also follows $\gN(\vzero, \mI)$. We therefore estimate its empirical mean $\mu_a$ and covariance $\Sigma_a$, please refer to the details in the Supplementary.

We compare the moment-matched Gaussian
$\gN(\vmu_a,\mSigma_a)$ with $\gN(\vzero, \mI)$
using the squared 2-Wasserstein distance~\cite{dowson1982frechet} and average
over the two directions:
\begin{equation}
\begin{aligned}
    D_{\mathrm{diff}}
    = & \frac{1}{2}\sum_{a\in\{h,v\}}
      \!\!\!W_2^2\!\left(
          \mathcal{N}(\mu_a,\Sigma_a),\mathcal{N}(0,I)
      \right)
      \\
      = & \frac{1}{2}\sum_{a\in\{h,v\}}
      \left[
          \|\mu_a\|_2^2+
          \operatorname{Tr}
          \left(\Sigma_a+I-2\Sigma_a^{1/2}\right)
      \right].
\end{aligned}
\label{eq:difference_score}
\end{equation}
This score measures mean and covariance deviations of local
difference vectors. Retaining the covariance matrix preserves cross-channel relationships among these differences that scalar flattening discards. The transport derivation is given in the Supplementary Materials.

\vspace{-2mm}


\paragraph{Spatial energy dependence.}
While local difference statistics characterize variations between neighboring latent vectors, spatial energy dependence measures how their magnitudes vary together across the latent field. Under the independent standard Gaussian prior, energies at distinct spatial locations are independent. We therefore measure spatial energy correlations as a complementary characterization of departure from this prior. Specifically, we Gaussianize within-image ranks separately for each channel, preserving spatial locations while normalizing marginal distributions. This yields coefficients $g_{c,p}$ and the energy field $e_p=C^{-1}\sum_c g_{c,p}^{2}$. For fixed spatial offsets $\mathcal{D}$, we compute
\begin{equation}
    T_{\mathrm{energy}}
    = \frac{1}{|\mathcal{D}|}
    \sum_{\delta\in\mathcal{D}}
    \operatorname{Corr}_{p\in\mathcal{P}_{\delta}}
    (e_p,e_{p+\delta})^2,
    \label{eq:energy_dependence}
\end{equation}
where $\operatorname{Corr}$ denotes Pearson correlation over valid spatial pairs $\mathcal{P}_{\delta}$. Squaring captures the magnitude of both positive and negative energy correlations. Larger $T_{\mathrm{energy}}$ indicates stronger departure from spatial independence and is empirically associated with lower quality. Details of rank Gaussianization and spatial offsets are provided in the Supplementary Materials.


\vspace{-1mm}
\paragraph{DIGS$^{*}$} \!\!\!combines complementary marginal, channel-wise, and spatial statistics. $D_{\mathrm{marg}}$, $D_{\mathrm{ch}}$, and $D_{\mathrm{diff}}$ quantify different deviations from the Gaussian prior, while $T_{\mathrm{energy}}$ captures spatial dependence in inverted latents:
\begin{equation}
    \mathrm{DIGS}^{*}(\vx)
    = \log \left(
        D_{\mathrm{marg}} \cdot D_{\mathrm{ch}}
        \cdot \sqrt{D_{\mathrm{diff}} \cdot T_{\mathrm{energy}}}
      \right).
    \label{eq:digs}
\end{equation}

 The logarithm transforms the multiplicative aggregation into an additive form and for numerical stability, we add $\epsilon=10^{-12}$ to each component before aggregation; these offsets are omitted from Eq.~\eqref{eq:digs} for brevity. Consistent with DIGS, a lower $\mathrm{DIGS}^{*}(\vx)$ indicates stronger observation-prior compatibility and is empirically associated with better perceptual quality.
\section{Experiments}
\label{Experiments}

\subsection{Experimental Setup}

\noindent\textbf{Datasets and evaluation groups.}
We evaluate DIGS on three authentically distorted image collections:
KonIQ-10k (10,073 images)~\cite{hosu2020koniq10k}, HRIQ (1,120
images)~\cite{huang2024hriq}, and SPAQ (11,125 smartphone
photographs)~\cite{fang2020spaq}. We use the supplied \texttt{MOS\_zscore}, MOS, and overall MOS, respectively; all three targets increase with perceived quality. We reserve 1,000 randomly selected KonIQ-10k images as a development set, denoted KonIQ-Dev, for hyperparameter selection. KonIQ-10k evaluation results are reported on the remaining 9,073 images.

\noindent\textbf{Baselines.}
We compare DIGS with three groups of no-reference IQA methods using the implementations provided by the pyiqa library\footnote{\url{https://github.com/chaofengc/IQA-PyTorch}}.
(i) Classical natural-scene-statistics approaches, including NIQE \cite{mittal2012niqe}, IL-NIQE \cite{zhang2015ilniqe}, and PIQE \cite{venkatanath2015pique}, which rely on handcrafted statistical priors.
(ii) Frozen foundation-model based approaches, represented by CLIP-IQA \cite{wang2023clipiqa}, which directly extract quality-related signals from pretrained representations without IQA-specific optimization.
(iii) Supervised deep IQA models, including HyperIQA \cite{su2020hyperiqa}, TReS \cite{golestaneh2022tres}, MUSIQ \cite{ke2021musiq}, MANIQA \cite{yang2022maniqa}, and TOPIQ-NR \cite{chen2024topiq}. These models are trained with human quality annotations and are included only as an upper reference for learned IQA predictors rather than a directly comparable training-free setting.

\noindent\textbf{Metrics and statistical protocol.}
We report Spearman rank-order correlation (SROCC) \cite{spearman1987proof} and Pearson linear
correlation (PLCC) \cite{pearson1895note} between its per-image scores and the MOS of the dataset. 
Raw DIGS is a \emph{deviation}: lower values indicate better quality. 

Because human MOS increases with perceptual quality, we use $-\mathrm{DIGS}$ when computing correlation metrics. Importantly, the sign conversion is fixed before evaluation and does not involve any dataset-specific calibration or fitting.
PLCC is computed directly, without a fitted nonlinear mapping. The scoring rule and direction are fixed across collections; neither MOS nor statistics from other test images enter any individual DIGS prediction.

\noindent\textbf{Implementation details.} Following the baseline setup of ~\cite{staniszewski2026taba}, we use the frozen SDXL-base model~\cite{podell2024sdxl} with DDIM inversion~\cite{song2020ddim} and an empty prompt. 20 inversion steps were selected on KonIQ-Dev as described in Sec \ref{Sec:sensitivity}. Further implementation details are provided in the Supplementary Materials.


\subsection{Agreement with Human Quality Judgments}

\begin{table*}[!t]
\centering
\small
\setlength{\tabcolsep}{6pt}
\renewcommand{\arraystretch}{1.0}
\caption{Comparison with existing no-reference IQA methods. The upper
block reports supervised models trained on KonIQ-10k, and the lower
block reports training-free  methods. Slashes
indicate unreported in-domain results. Gray entries denote methods
requiring quality-label training, and the best and second-performing entries are \textbf{bold} and \underline{underlined}.}

\label{tab:combined_comparison}
\begin{tabular}{clccccccc}
\hline
\multirow{2}{*}{\shortstack{Quality-label\\training}} &\multirow{2}{*}{Methods}
& \multicolumn{2}{c}{KonIQ-10k}
& \multicolumn{2}{c}{HRIQ}
& \multicolumn{2}{c}{SPAQ} \\
\cline{3-4}\cline{5-6}\cline{7-8}
& & SROCC$\uparrow$ & PLCC$\uparrow$
& SROCC$\uparrow$ & PLCC$\uparrow$
& SROCC$\uparrow$ & PLCC$\uparrow$ \\
\hline

Yes &\textcolor{gray}{HyperIQA}
& \multicolumn{2}{c}{\textcolor{gray}{Training set}}
& \textcolor{gray}{0.482}
& \textcolor{gray}{0.798}
& \textcolor{gray}{0.844}
& \textcolor{gray}{0.841} \\

Yes &\textcolor{gray}{TReS}
& \multicolumn{2}{c}{\textcolor{gray}{Training set}}
& \textcolor{gray}{0.745}
& \textcolor{gray}{0.736}
& \textcolor{gray}{0.418}
& \textcolor{gray}{0.417} \\

Yes &\textcolor{gray}{MUSIQ}
& \multicolumn{2}{c}{\textcolor{gray}{Training set}}
& \textcolor{gray}{0.826}
& \textcolor{gray}{0.828}
& \textcolor{gray}{0.603}
& \textcolor{gray}{0.551} \\

Yes &\textcolor{gray}{MANIQA}
& \multicolumn{2}{c}{\textcolor{gray}{Training set}}
& \textcolor{gray}{0.682}
& \textcolor{gray}{0.668}
& \textcolor{gray}{0.080}
& \textcolor{gray}{0.074} \\

Yes &\textcolor{gray}{TOPIQ-NR}
& \multicolumn{2}{c}{\textcolor{gray}{Training set}}
& \textcolor{gray}{0.812}
& \textcolor{gray}{0.798}
& \textcolor{gray}{0.467}
& \textcolor{gray}{0.482} \\

\hline

No&NIQE
& 0.527 & 0.474
& 0.610 & 0.593
& 0.504 & 0.472 \\

No&IL-NIQE
& 0.494 & 0.476
& 0.270 & 0.280
& \underline{0.692} & 0.637 \\

No&PIQE
& 0.106 & 0.187
& -0.022 & 0.142
& 0.064 & 0.072 \\

No&CLIP-IQA
&\underline{0.685} & \underline{0.685}
&\underline{0.725} & \underline{0.709}
&0.666 & 0.643 \\

No&DIGS (ours)
& 0.516 & 0.482
& 0.612 & 0.602
& 0.671 & \underline{0.664} \\

No&DIGS$^{*}$ (ours)
& \textbf{0.696} & \textbf{0.698}
& \textbf{0.729} & \textbf{0.716}
& \textbf{0.713} & \textbf{0.701} \\

\hline
\end{tabular}

\end{table*}

We first investigate whether diffusion inversion statistics provide a reliable quality signal. As shown in Figure \ref{fig:teaser}, DIGS exhibits a clear monotonic correlation with MOS across different authentic distortion datasets. The scatter distributions show that images with higher perceptual quality generally produce lower DIGS values, while lower-quality images tend to induce larger deviations from the Gaussian prior. This observation supports our hypothesis that the compatibility between an image observation and the pretrained diffusion prior can be reflected through the statistical properties of the recovered latent.

Table~\ref{tab:combined_comparison} shows that DIGS$^{*}$ achieves the highest SROCC and PLCC among the evaluated training-free methods on all datasets, outperforming both natural-scene-statistics methods and CLIP-based IQA. Compared with DIGS, the additional channel-wise and spatial statistics in DIGS$^{*}$ yield higher correlations on every dataset. These gains are achieved by using a fixed statistical readout of inversion latents with the Gaussian prior of a frozen diffusion model as a reference, without quality-supervised training, reference images, or learned quality prompts.

\subsection{Sensitivity to Statistical Quality Measures}
\paragraph{Ablation study.} 
\begin{table}[!htbp]
   
    \centering
    \caption{Component ablations. The full DIGS row uses the main fixed protocol.}

    \label{tab:component_ablation} \setlength{\tabcolsep}{5pt}
    
    \begin{tabular}{lcccc}
      \hline
      \multirow{2}{*}{Variant}
      & \multicolumn{2}{c}{KonIQ-10k}
      & \multicolumn{2}{c}{HRIQ} \\
      \cline{2-3}\cline{4-5}
      & SROCC$\uparrow$
      & PLCC$\uparrow$
      & SROCC$\uparrow$
      & PLCC$\uparrow$ \\
      \hline
    
      w/o kurtosis
      & 0.299 & 0.292
      & 0.445 & 0.429 \\
    
      w/o skewness
      & 0.465 & 0.429
      & 0.546 & 0.541 \\

      DIGS (ours)
      & \textbf{0.516} & \textbf{0.482}
      & \textbf{0.612} & \textbf{0.602} \\
    
\hline

      $D_{\mathrm{diff}}$
      & 0.426 & 0.423
      & 0.439 & 0.440 \\

      $T_{\mathrm{energy}}$
      & 0.133 & 0.158
      & 0.299 & 0.310 \\

      $D_{\mathrm{ch}}$
      & 0.283 & 0.268
      & 0.318 & 0.266 \\


  \hline

      w/o $T_{\mathrm{energy}}$
      \!\!\!
      & 0.553 & 0.537
      & 0.617 & 0.600 \\

      w/o $D_{\mathrm{ch}}$
      & 0.558 & 0.547
      & 0.637 & 0.626 \\

      w/o $D_{\mathrm{marg}}$
      & 0.536 & 0.529
      & 0.594 & 0.581 \\

      w/o $D_{\mathrm{diff}}$
      & 0.533 & 0.508
      & 0.620 & 0.603 \\

    DIGS$^{*}$ (ours)
    & \textbf{0.696} & \textbf{0.698}
    & \textbf{0.729} & \textbf{0.716} \\

  \hline
      \end{tabular}%
    
\end{table}
We conduct ablation studies to investigate the contribution of different statistical components. As shown in the upper block of Table~\ref{tab:component_ablation}, removing skewness or kurtosis degrades performance, while kurtosis contributes more significantly to the final quality correlation. Both asymmetry and tail characteristics of inversion latents carry quality-related information, and combining them yields a more effective Gaussianity-based quality signal.

For DIGS$^{*}$, we evaluate the individual components in the middle block of Table~\ref{tab:component_ablation}. By combining marginal, channel-wise, and spatial statistics, the full formulation captures quality-related variations in inversion latents and achieves stronger correlations than individual spatial or channel-wise components.
We also conduct leave-one-component-out ablations in the bottom block of Table~\ref{tab:component_ablation}. All four components contribute to the final formulation: removing any one reduces both SROCC and PLCC on both datasets.

\vspace{-2mm}


\paragraph{Comparison of different measures.}
We compare DIGS with several commonly used statistical distances to examine whether generic distribution matching is sufficient for measuring inversion atypicality. In Figure \ref{fig:alternative}, most distribution distances achieve weaker correlation with MOS compared with DIGS. While $\sqrt{JB}$ and $Gaussian$ $W_2$ provide meaningful quality signals by capturing certain aspects of non-Gaussianity or spatial deviation, they do not consistently characterize the quality-related variations in inversion latents.
The superior performance of DIGS indicates that the shape statistics of standardized latent coefficients, especially skewness and kurtosis, provide a more suitable representation of diffusion-prior mismatch for no-reference image quality assessment. More detailed computation processes are provided in the supplementary materials.

\begin{figure*}[!t]
    \centering
    \begin{minipage}[t]{0.32\textwidth}
        \vspace{0pt}
        \centering
        \parbox[c][3.4cm][c]{\linewidth}{%
            \centering
            \includegraphics[
                width=\linewidth,
                height=3.7cm,
                keepaspectratio,
                trim=0 18pt 0 0,
                clip
            ]{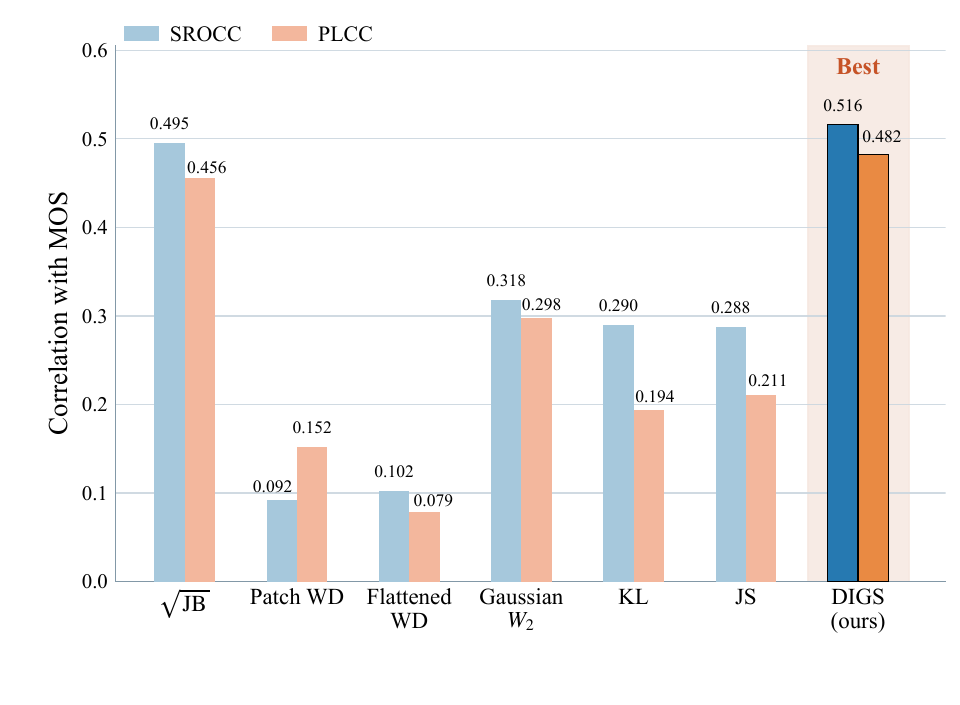}%
        }\par
        \caption{Comparison of alternative statistical quality measures on KonIQ-10k.}
        \label{fig:alternative}
    \end{minipage}\hfill
    \begin{minipage}[t]{0.32\textwidth}
        \vspace{0pt}
        \centering
        \parbox[c][3.4cm][c]{\linewidth}{%
            \centering
            \includegraphics[
                width=\linewidth,
                height=3.4cm,
                keepaspectratio
            ]{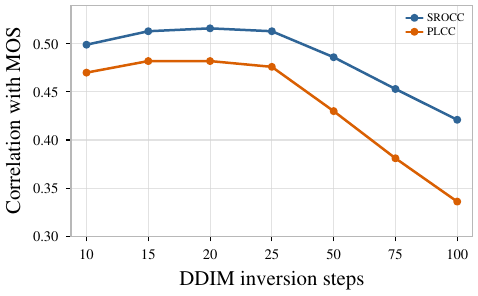}%
        }\par
        \caption{Sensitivity to the number of DDIM inversion steps on KonIQ-Dev. Both SROCC and PLCC peak at 20 steps.}
        \label{fig:step}
    \end{minipage}\hfill
    \begin{minipage}[t]{0.32\textwidth}
        \vspace{0pt}
        \centering
        \parbox[c][3.4cm][c]{\linewidth}{%
            \centering
            \includegraphics[
                width=\linewidth,
                height=3.4cm,
                keepaspectratio
            ]{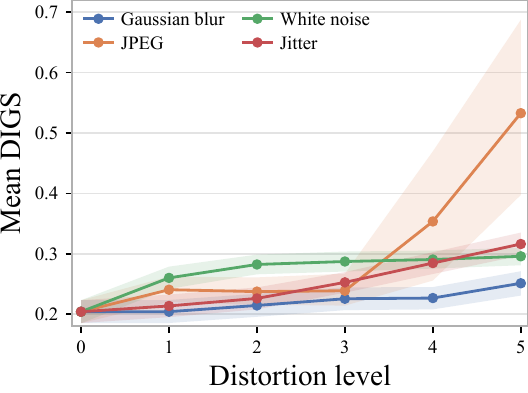}%
        }\par
        \caption{Effect of distortion severity. Curves show mean scores and shaded regions indicate the 95\% confidence interval.}
        \label{fig:degradation_four}
    \end{minipage}
\end{figure*}

\subsection{Sensitivity to Inversion Settings}
\label{Sec:sensitivity}



\noindent\textbf{Inversion operator and diffusion backbone.} We further investigate the sensitivity of DIGS$^{*}$ to different inversion operators and diffusion backbones, keeping the shared evaluation settings fixed. Table~\ref{tab:operator_backbone} shows that DIGS$^{*}$ maintains meaningful correlations with human judgments across different operators and backbones. For operators, DDIM achieves the highest correlation, closely followed by EDICT. Across the backbones, SROCC decreases from 0.696 for SDXL to 0.568 for DiT and 0.450 for PixelDiT. To investigate these differences, we compute $\mathit{MSE}_{\mathrm{i}}$, the MSE between the input image and its reconstruction obtained by denoising the inverted latent along the same trajectory. Larger reconstruction errors generally accompany lower SROCC, as observed for Euler, DiT, and PixelDiT, suggesting that the inversion error may explain the performance differences.

\begin{table}[!htbp]
\centering
\caption{Sensitivity of DIGS$^{*}$. The left panel compares inversion operators, while the right panel evaluates different diffusion backbones using the corresponding DIGS$^{*}$ readout. For EDICT, we report the arithmetic mean of the DIGS scores computed separately from the two coupled inverted latents.}
\label{tab:operator_backbone}

\footnotesize
\setlength{\tabcolsep}{2pt}
\resizebox{\columnwidth}{!}{%
\begin{tabular}{@{}lcc@{\hspace{8pt}}lcc@{}}
\toprule
\multicolumn{3}{c}{(a) Inversion operators}
& \multicolumn{3}{c}{(b) Diffusion backbones} \\
\cmidrule(lr){1-3}\cmidrule(lr){4-6}
Operator
& SROCC/PLCC
& $\mathit{MSE}_{\mathrm{i}}$
& Backbone
& SROCC/PLCC
& $\mathit{MSE}_{\mathrm{i}}$ \\
\midrule
DDIM \cite{song2020ddim}
& 0.696/0.698 & 0.004
& SDXL \cite{podell2024sdxl}
& 0.696/0.698 & 0.004 \\

EDICT \cite{wallace2023edict}
& 0.694/0.695 & $\approx 0$
& DiT \cite{peebles2023dit}
& 0.568/0.569 & 0.020 \\

Euler \cite{karras2022edm}
& 0.651/0.638 & 0.011
& PixelDiT \cite{yu2026pixeldit}
& 0.450/0.427 & 0.057 \\
\bottomrule

\end{tabular}%
}
\vspace{-1mm}
\end{table}


\vspace{-3mm}
\paragraph{Inversion steps.}
The terminal latent depends on the discretization of the inverse trajectory. 
We compare seven DDIM step counts on KonIQ-Dev while keeping SDXL, the empty prompt, and the DIGS readout fixed. In Figure \ref{fig:step}, the correlation initially improves as the number of inversion steps increases from 10 to 20, while further increases lead to a gradual performance decrease. This indicates that the inversion process requires an appropriate trajectory length to preserve quality-related statistical characteristics while mapping the observation into the diffusion latent space. We therefore adopt 20-step DDIM inversion as the default setting for evaluation.

\subsection{Effect of Different Degradations} 


We further investigate whether DIGS responds consistently to different levels of image degradation. Using fixed-content images from KADID-10K~\cite{lin2019kadid10k}, we progressively increase the severity of Gaussian blur, JPEG compression, white noise, and jitter, and measure the DIGS scores. From Figures \ref{fig:monotonicity}\&\ref{fig:degradation_four}, DIGS generally increases with distortion severity across different degradation types, indicating that stronger degradations lead to larger deviations from the diffusion prior. Among them, Gaussian blur, white noise, and jitter exhibit clear monotonic trends, while JPEG compression shows a similar overall increase with slight decreases at low severity levels and fluctuations at high severity levels. These results demonstrate that DIGS can capture progressive quality degradation without relying on predefined distortion categories.

\subsection{Patch Gaussianity}
We further examine the spatial information captured by inverted latents. We partition each inverted latent into patches and compute their DIGS scores to construct the heatmaps in Figure~\ref{fig:patch_gaussianity}. High-quality regions generally yield lower DIGS scores, indicating greater consistency with the Gaussian prior, while lower-quality regions tend to show the opposite trend. This spatial correspondence is particularly evident in the ladybug and flower examples, where the heatmaps broadly reflect transitions between sharp and blurred regions. These observations suggest that inversion latents preserve spatially localized information about image detail, providing an intuitive way to locate low-quality regions beyond a global quality score.

\vspace{-1mm}

\begin{figure}[H] \centering \includegraphics[width=1\linewidth]{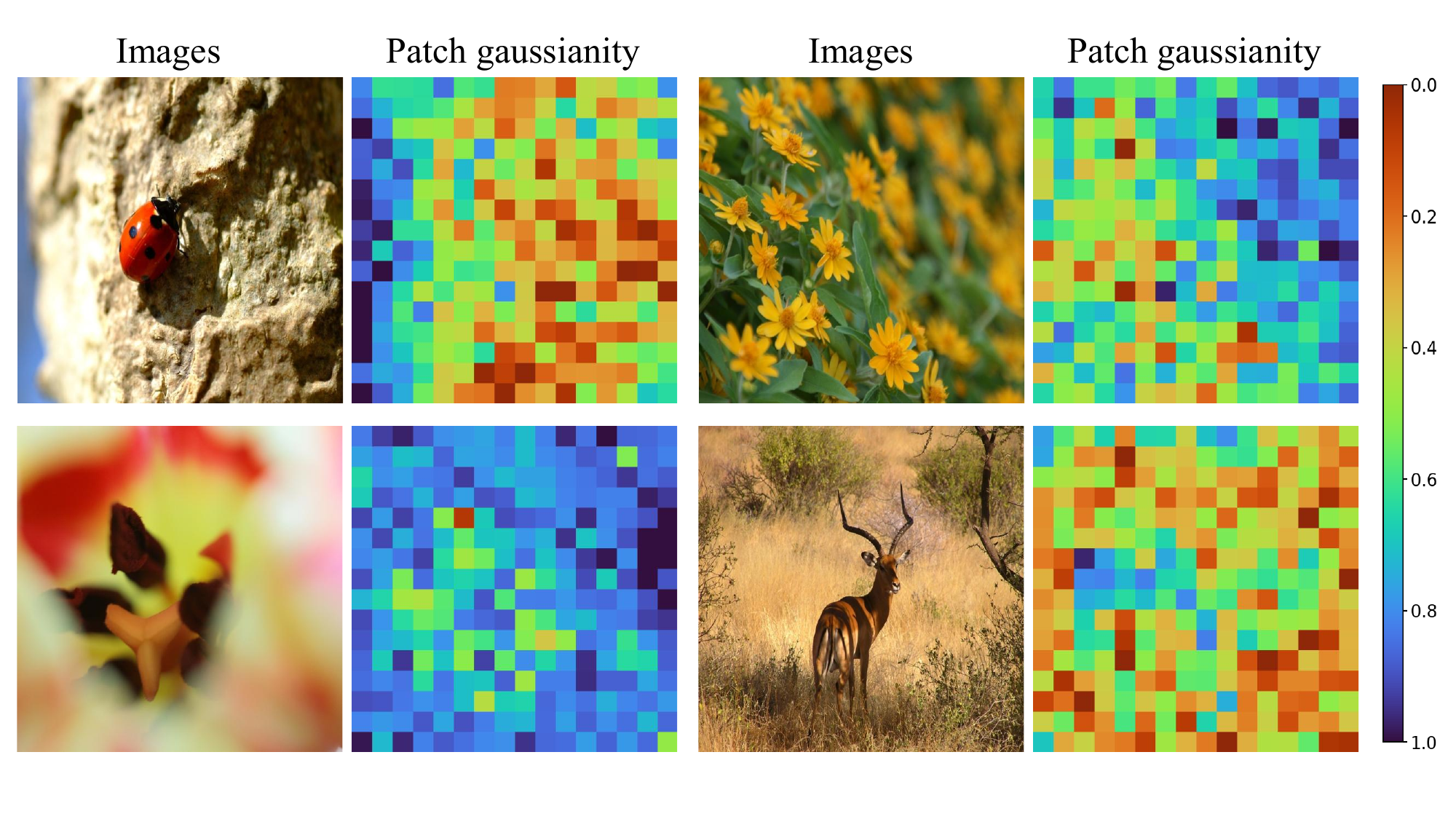} 

\vspace{-1mm}

\caption{Patch-wise DIGS heatmaps of inverted latents. Each inverted latent is divided into patches, and DIGS is computed separately for each patch. The resulting scores are mapped to $[0,1]$, with warmer colors indicating lower DIGS values.} \label{fig:patch_gaussianity} \end{figure}

\vspace{-4mm}

\section{Conclusion}

In this work, we reveal a previously unexplored property of diffusion inversion: the Gaussianity of recovered noise provides a measurable signature of the compatibility between an image and a learned generative prior. We introduce DIGS, a training-free measure of image--prior compatibility based on the statistical deviation of inversion noise from the intrinsic Gaussian prior, and extend it with complementary latent statistics in DIGS$^*$. Extensive experiments demonstrate that inversion Gaussianity consistently correlates with perceptual quality across diverse distortions and diffusion configurations. Patch-level analysis further suggests that this relationship extends to individual image regions. Our results establish diffusion inversion as a new measurement space for understanding image--prior interactions, suggesting broader opportunities for probing the internal representations of foundation generative models. \FloatBarrier
\fi

{
    \small
    \bibliographystyle{ieeenat_fullname}
    \bibliography{main}
}

\ifsupplementonly\else
  
\fi

\end{document}